\PassOptionsToPackage{table}{xcolor}
\documentclass[11pt]{article}

\usepackage[preprint]{acl}

\usepackage{times}
\usepackage{latexsym}

\usepackage[T1]{fontenc}

\usepackage[utf8]{inputenc}
\usepackage{newunicodechar}
\newunicodechar{–}{\textendash}
\newunicodechar{’}{\textquoteright}

\usepackage{microtype}

\usepackage{inconsolata}

\usepackage{graphicx}
\usepackage{booktabs}
\usepackage{multirow}
\usepackage{array}
\usepackage{tabularx}
\usepackage{amsmath,amssymb}
\usepackage{bm}
\usepackage{enumitem}
\usepackage[most]{tcolorbox}
\usepackage{hyperref}
\usepackage{url}
\usepackage{float}
\usepackage{makecell}
\usepackage{flushend}
\usepackage{wrapfig}
\usepackage{pifont}
\usepackage{changepage}
\usepackage{textgreek}

\usepackage{longtable}
\definecolor{improve}{RGB}{225,242,225}

\usepackage[most]{tcolorbox}

\newtcblisting{promptbox}[1]{
  listing only,
  breakable,
  enhanced,
  width=\linewidth,
  colback=white,
  colframe=black!55,
  boxrule=0.4pt,
  arc=1pt,
  left=5pt,
  right=5pt,
  top=4pt,
  bottom=4pt,
  title={#1},
  fonttitle=\bfseries\small,
  coltitle=black,
  attach boxed title to top left={xshift=5pt,yshift=-2pt},
  boxed title style={
    colback=white,
    colframe=white,
    boxrule=0pt,
    left=1pt,
    right=1pt,
    top=0pt,
    bottom=0pt
  },
  listing options={
    basicstyle=\ttfamily\scriptsize,
    breaklines=true,
    breakatwhitespace=false,
    columns=fullflexible,
    keepspaces=true,
    showstringspaces=false,
    aboveskip=0pt,
    belowskip=0pt
  }
}

\title{MarketingSynth: Grounding and Calibrating Synthetic Audiences for Marketing Research}

\author{%
  Jinyi Ye\textsuperscript{1,2}\thanks{Work done during an internship at Adobe Research.}
  \quad Sunav Choudhary\textsuperscript{2}
  \quad Ishita Dasgupta\textsuperscript{2}
  \quad Mustafa Doga Dogan\textsuperscript{2} \\
  \normalfont
  \textsuperscript{1}University of Southern California
  \quad \textsuperscript{2}Adobe Research \\
  \texttt{jinyiy@usc.edu} \\
  \texttt{\{schoudha, idasgupt, doga\}@adobe.com}
}

\begin{document}
\maketitle
\begin{abstract}
Synthetic audiences built on large language models (LLMs) can complement human research in marketing, yet it remains unclear what kinds of human data and how much are needed for faithful simulation. We study this question by building \textsc{MarketingSynth}, a matched human–synthetic framework that systematically tests the role of human data in persona grounding, response process elicitation, and population calibration. Using 1,051 human survey records across 39 software marketing creatives and synthetic responses from two multimodal LLMs, we identify distinct roles for human data across three levels of fidelity: context-relevant behavioral attributes improve individual fidelity (from $r=.067$ with demographics alone to $r=.489$); intermediate constructs support the diagnosis of process fidelity through construct–outcome relationships; and small human samples (25–200 respondents) calibrate compression and distortion in population estimates. We discuss these results and provide a practical guide for grounding and calibrating synthetic audience with human data.
\end{abstract}

\section{Introduction}
\label{sec:intro}

Marketing research often requires anticipating how people will respond to products, messages, and experiences before sufficient human data can be collected. Synthetic audiences based on large language models (LLMs) offer a potential complement, enabling researchers to test ideas at greater scale and speed \citep{lappas2026synthetic}. Recent work has explored this possibility in A/B testing \citep{rieder2026simab}, UX evaluation \citep{holter2026uxcascade}, video ad pretesting \citep{hung2025simtube, shrestha2026mllm}, customer journey simulation \citep{lu2026multiturn, castelo2026simgym}, and product-discovery interviews \citep{wang2026interview}. Yet realizing this potential requires understanding when, what kinds of, and how much human data are needed for synthetic audiences to faithfully reproduce human responses.

Prior research points to three dimensions of synthetic audience fidelity. \textit{Individual fidelity} captures how well synthetic respondents reproduce human responses and individual differences \citep{netzer2026synthetic, wang2026understanding}. \textit{Process fidelity} concerns whether they reproduce the intermediate reasoning or states underlying those responses \citep{li2025hugagent, wu2026humanlm}, while \textit{population fidelity} captures response distributions and statistical relationships at the aggregate level \citep{lukauskas2026plausible, meister2025benchmarking}.
Approaches to improving fidelity range from richer, human-grounded personas \citep{wang2025deeppersona, ye2026metapersona, park2024generative}, to modeling latent psychological states and reasoning processes \citep{li2025hugagent,wu2026humanlm}, and population calibration \citep{krsteski2026valid, arbour2026variance}. However, these fidelity dimensions are typically studied separately, leaving unclear when LLM-supplied information is sufficient and when human data are needed.

\begin{figure*}[t]
\centering
\includegraphics[width=\textwidth]{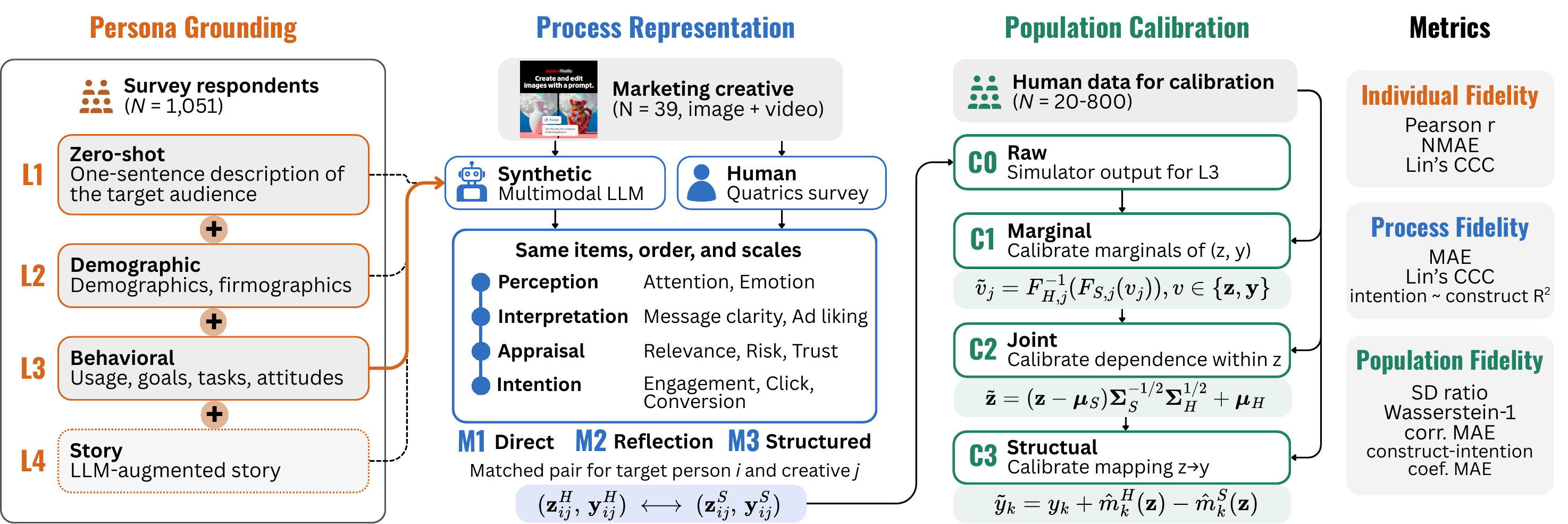}
\caption{
\textbf{Overview of \textsc{MarketingSynth}.}
The framework evaluates synthetic audiences through three stages.
\textbf{(1) Persona grounding} varies the information used to represent each respondent.
\textbf{(2) Process representation} elicits matched human and synthetic responses to the same creative across perception, interpretation, appraisal, and intention.
\textbf{(3) Population calibration} uses human responses of different sample sizes to align marginal distributions, covariance structure, and downstream relationships.
The three stages are evaluated using measures of individual, process, and population fidelity, respectively.
}
\label{fig:overview}
\end{figure*}

Marketing creatives provide a useful testbed because the same content elicits heterogeneous responses across people, allowing individual, process, and population fidelity to be studied within a common task. We develop \textsc{MarketingSynth}, a matched human–synthetic framework built on 1,051 human survey records across 39 deployed image and video creatives and synthetic responses from two multimodal LLMs. As detailed in Figure~\ref{fig:overview}, the framework examines persona grounding, response process elicitation, and population calibration within the same matched human–synthetic setting.
We ask three questions:

\begin{description}
\item[\textit{RQ\ding{182}}] \textit{What persona information is needed to reproduce individual differences?} (\S\ref{sec:E1})
\item[\textit{RQ\ding{183}}] \textit{What is gained by modeling intermediate response processes?} (\S\ref{sec:E2})
\item[\textit{RQ\ding{184}}] \textit{How much human data is needed to calibrate population-level distortions?} (\S\ref{sec:E3})
\end{description}




Our results show that human data play distinct roles in tackling with failures in three levels of fidelity, respectively. 
\ding{182} For individual fidelity, respondent-specific behavioral information improves synthetic–human correspondence across engagement, click, and conversion intentions ($r=.037$–$.127$ with demographics alone vs.\ $.423$–$.555$ with behavioral grounding); LLM-inferred attributes do not recover this gain.
\ding{183} For process fidelity, structured elicitation improves absolute response agreement, while intermediate constructs reveal where synthetic construct–outcome relationships diverge from human responses. \ding{184} For population fidelity, limited human calibration data can correct systematic compression and distortion in synthetic estimates, with different properties requiring 25–200 respondents and corrections extending to held-out respondents and creatives. An additional experiment shows that the advantage of behaviorally grounded personas in single-creative evaluation does not generalize to pairwise forced-choice preferences. In \S\ref{sec:discussion}, we discuss how these findings inform the collection of grounding information and the allocation of human-data budgets across fidelity targets and downstream tasks.

\section{Related Work}
\label{sec:related}

Synthetic user research increasingly evaluates responses to multimodal stimuli and interactive environments, including recommender systems, interfaces, and marketing creatives \citep{bougie2025simuser, hung2025simtube, shin2025postermate, holter2026uxcascade, castelo2026simgym, rieder2026simab, maier2025ssr, shrestha2026mllm}. These applications depend on representing heterogeneous users well enough to anticipate how different people respond to the same experience or creative. Recent work has moved beyond demographic conditioning by incorporating interviews, behavioral histories, and adaptively collected evidence \citep{park2024generative,orlikowski2025beyond,lu2026multiturn,su2026adaptive}. Recent evidence suggests that task-relevant information is more useful than simply adding more information \citep{ye2026metapersona,netzer2026synthetic,he2024psychometric,wang2026understanding}, but leaves open whether that information must be observed from the target person or can be inferred by the LLM. We examine this distinction by varying persona content and comparing human-reported attributes with LLM-inferred and generated alternatives.

A parallel literature extends synthetic user simulation beyond final responses by modeling behavioral trajectories, rationales, and latent psychological states \citep{lu2026multiturn,li2025hugagent,wu2026humanlm,wang2026opera,binz2024turning}. Domain-specific response processes have received less attention in marketing applications. Drawing on advertising information-processing, hierarchy-of-effects, and behavioral-intention theories \citep{macinnis1989information,lavidge1961model,ajzen1991}, we organize responses to marketing creatives into perception, interpretation, appraisal, and intention. The intermediate constructs capture how respondents attend to and interpret a creative, evaluate its relevance and implications, and form downstream intentions. This representation allows us to test whether structured elicitation improves outcome fidelity and whether synthetic construct--outcome relationships correspond to those observed in humans.

On a larger scale, synthetic populations can exhibit distorted statistical relationships even when aggregate responses appear plausible \citep{santurkar2023whose,wang2025flatten,meister2025benchmarking,lukauskas2026plausible}. Existing methods use human data to align reference distributions or correct population estimates \citep{hu2025population,krsteski2026valid,arbour2026variance,shi2026bacon}, but provide less guidance on calibrating relationships among responses and with downstream outcomes. We extend calibration to three targets: marginal distributions, cross-construct dependence, and construct–outcome relationships. We then estimate how much human data each target requires and whether the corrections extend to held-out respondents and creatives.

\section{Experimental Framework}
\label{sec:method}

\subsection{Human Subject Study and Measures}
\label{sec:human}

\paragraph{Stimuli and participants.}
We study 39 marketing creatives deployed on social media between 2023 and 2026, comprising 19 images and 20 videos across five widely used commercial software products spanning creative design and document management. Creatives were purposively selected to cover variation across products, markets, target audiences, and campaign contexts. We recruited adult participants fluent in English through Prolific across North America, Europe, Australia and New Zealand, East and Southeast Asia, and India, using study-specific eligibility criteria corresponding to the target audiences of the creatives. Each participant evaluated one focal creative per session. After prespecified data cleaning, the full study contains 1,051 valid survey records. All participants provided informed consent, and the study protocol was approved by our institutional review board. Additional recruitment, assignment, and sample details are provided in Appendix~\ref{app:survey}.

\paragraph{Response and persona measures.}
In each session, a participant views a single creative and evaluates seven intermediate constructs and three behavioral intentions. The intermediate constructs cover perception (attention and emotion), interpretation (message clarity), and appraisal (ad liking, perceived relevance, risk, and trust); engagement, click, and conversion form the downstream intentions. The survey also collects respondent-specific background and behavioral information used for persona grounding. Appendix~\ref{app:measures} provides the complete questionnaire, scoring rules, and survey interface.

\subsection{Persona Grounding}
\label{sec:persona}

\begin{figure}[t]
\centering
\includegraphics[width=0.9\linewidth]{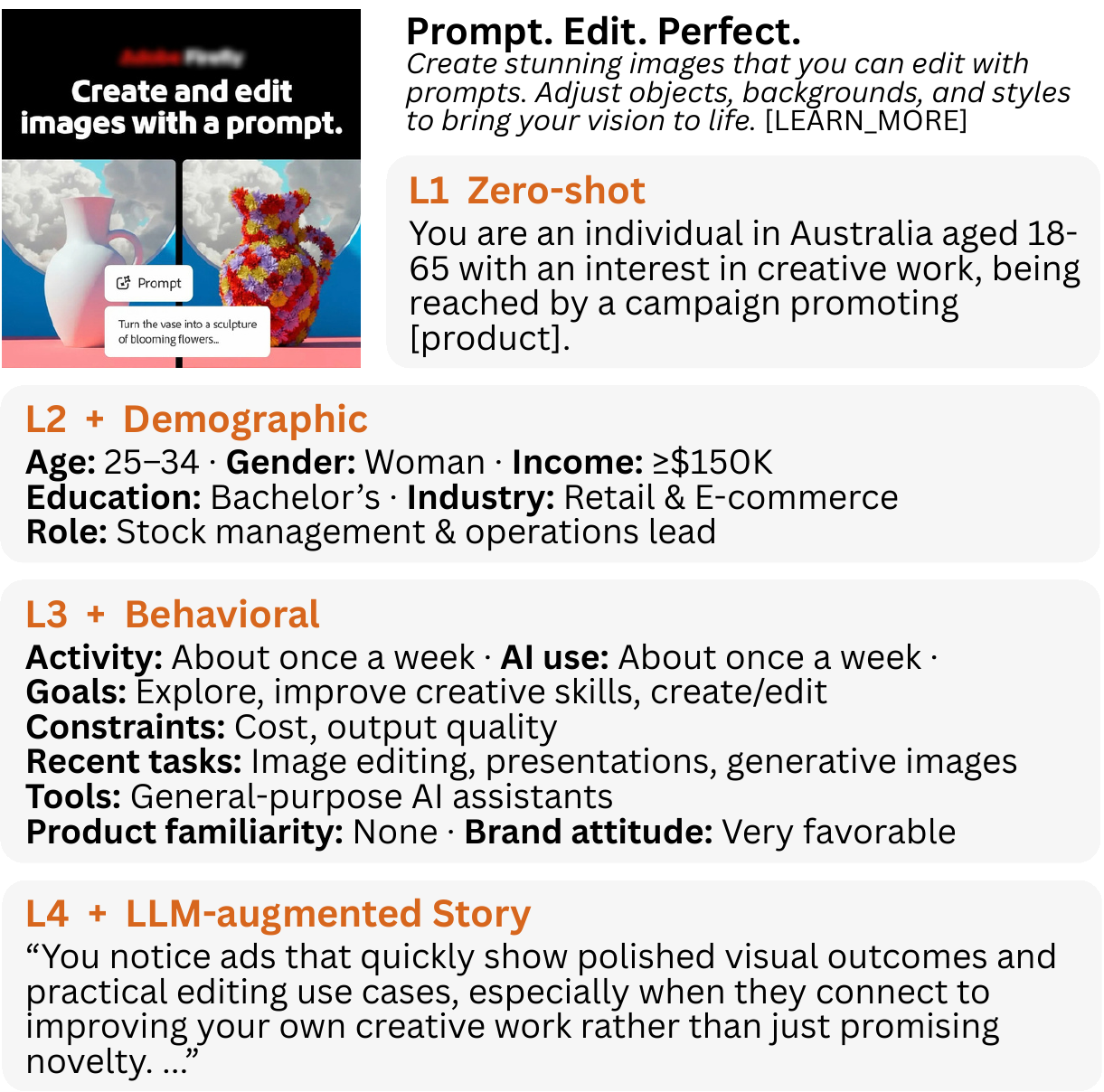}
\caption{Example creative and progressively enriched persona representation. L1 is derived from campaign metadata, L2–L3 contain respondent attributes collected through the survey, and L4 is an LLM-inferred preference profile based on the collected information.}
\label{fig:persona}
\end{figure}

We construct four cumulative persona layers that vary the amount and source of information available to the simulator (Figure~\ref{fig:persona}). L1 (\textit{Zero-shot}) contains only the target-audience description from campaign metadata. L2 (\textit{Demographic}) adds respondent-reported demographic, professional, and device attributes. L3 (\textit{Behavioral}) further adds self-reported experience, recent activities and tool use, goals and constraints, prior product familiarity, baseline purchase intention, and brand attitude. Because the L2--L3 attributes are independent of the creative, they are collected once and reused across creatives. L4 (\textit{Story}) adds an LLM-generated, second-person description of likely advertising-response tendencies inferred from L1--L3, covering attention triggers, value judgments, click drivers, and barriers. This final layer introduces model-inferred tendencies without requiring additional respondent data. Complete fields and prompts are provided in Appendix~\ref{app:simulation}.

\subsection{Response Process and Simulation}
\label{sec:simulation}

We represent creative response using a theory-informed sequence of perception, interpretation, appraisal, and intention (Figure~\ref{fig:overview}), drawing on advertising information-processing, hierarchy-of-effects, and behavioral-intention theories \citep{macinnis1989information,lavidge1961model,ajzen1991}. The sequence organizes the elicitation procedure without assuming a causal ordering among the measured constructs.

Each synthetic respondent is paired with the human respondent supplying its persona information and evaluates the same creative. For respondent $i$ and creative $j$, we denote the matched responses as
\begin{equation}
(\mathbf z^H_{ij},\mathbf y^H_{ij})
\longleftrightarrow
(\mathbf z^S_{ij},\mathbf y^S_{ij}),
\end{equation}
where $H$ and $S$ denote human and synthetic responses; $\mathbf z$ contains the seven intermediate constructs and $\mathbf y$ the three behavioral intentions.

We compare three elicitation procedures while holding the persona and creative fixed. M1 (\textit{Direct}) elicits intentions directly. M2 (\textit{Reflection}) first elicits an open-ended reaction and then the same intentions. M3 (\textit{Structured}) elicits the seven intermediate constructs in perception--interpretation--appraisal order before the intentions.

\texttt{Gemini-3.8-flash} serves as the primary simulator, with \texttt{qwen3.8-27b} used for cross-model replication. Both models natively accept image and video inputs, allowing the same simulation pipeline to operate directly on both creative formats without external video preprocessing \citep{shrestha2026mllm}. Model configurations, prompts, and generation settings are provided in Appendix~\ref{app:simulation}.

\subsection{Fidelity Evaluation and Population Calibration}
\label{sec:evaluation}

\paragraph{Fidelity metrics.}
Individual fidelity measures human--synthetic correspondence across respondents within each creative, following prior work that evaluates individual-level simulation through within-question, across-person correspondence \citep{netzer2026synthetic}. We report Pearson $r$ for relative between-person correspondence, normalized MAE (NMAE) for absolute response error, and Lin's concordance correlation coefficient (CCC) for agreement in location and scale \citep{lin1989concordance}. Pearson correlations are aggregated across creatives on the Fisher-$z$ scale, following prior individual-level simulation evaluations \citep{park2024generative}. Process fidelity compares human and synthetic intermediate--outcome relationships using standardized regression coefficients and explained variance ($R^2$). Population fidelity evaluates marginal distributions, covariance structure, and intermediate--outcome relationships using SD ratio, normalized Wasserstein-1 distance, correlation MAE, and coefficient MAE. Complete metric definitions and uncertainty estimation are provided in Appendix~\ref{app:metrics}.

\paragraph{Population calibration.}
We perform population calibration on synthetic responses generated using L3 personas, allowing us to examine population-level discrepancies that remain after incorporating respondent-specific behavioral information. The uncalibrated responses define C0 (\textit{Raw}), followed by three cumulative calibration stages using matched human responses. C1 (\textit{Marginal}) uses empirical quantile mapping to align each response distribution:
\begin{equation}
\widetilde{v}
=
F_H^{-1}\!\left(F_S(v)\right),
\label{eq:c1}
\end{equation}
where $v$ indexes a component of $(\mathbf z,\mathbf y)$. C2 (\textit{Joint}) additionally aligns covariance among the seven intermediate constructs through a whitening--recoloring transformation:
\begin{equation}
\widetilde{\mathbf z}
=
(\mathbf z-\boldsymbol{\mu}_S)
\boldsymbol{\Sigma}_S^{-1/2}
\boldsymbol{\Sigma}_H^{1/2}
+
\boldsymbol{\mu}_H.
\label{eq:c2}
\end{equation}
C3 (\textit{Structural}) adjusts each intention according to the difference between the fitted human and synthetic intermediate--outcome mappings:
\begin{equation}
\widetilde{y}_k
=
y_k
+
\widehat{m}_k^H(\mathbf z)
-
\widehat{m}_k^S(\mathbf z).
\label{eq:c3}
\end{equation}
Calibration parameters are estimated on a human calibration sample and evaluated on held-out responses. We vary the calibration sample size to estimate the human-data requirement of each target; implementation details and evaluation splits are provided in Appendix~\ref{app:calibration}.

\section{Main Results}

We report results for \texttt{gemini-3.8-flash} throughout this section; replications with \texttt{qwen3.8-27b} are reported in Appendix~\ref{app:results}.

\subsection{RQ1: Persona Grounding and Individual Fidelity}
\label{sec:E1}

\begin{figure*}[t]
\centering
\includegraphics[width=\textwidth]{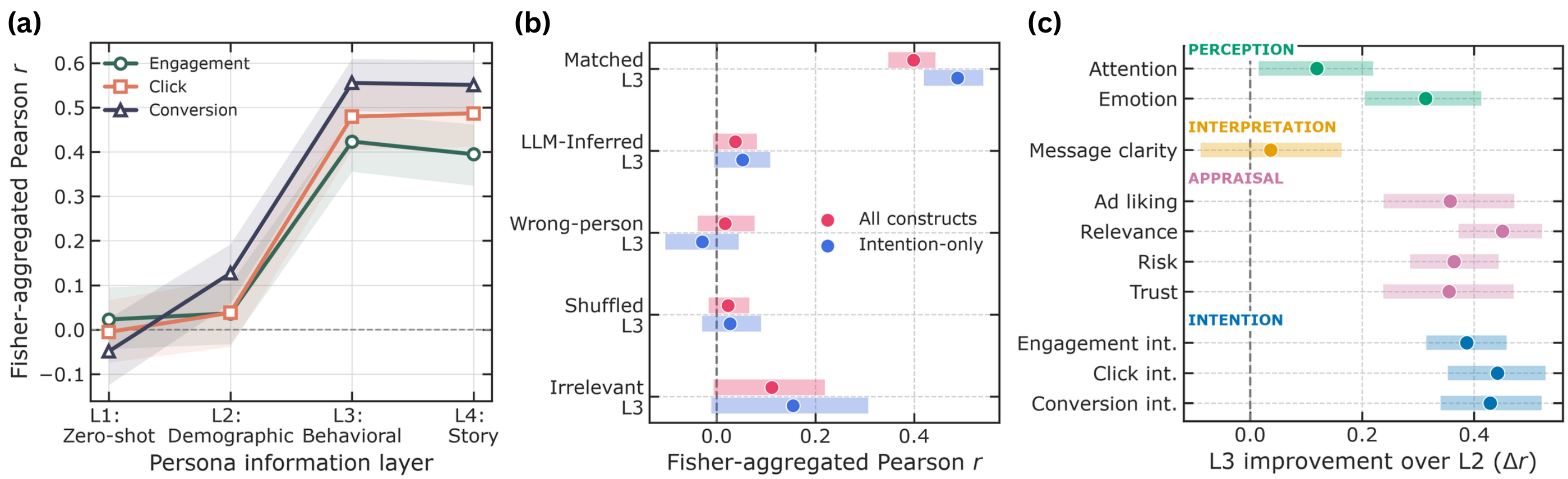}
\caption{
\textbf{Individual fidelity across persona information layers.}
Pearson correlations measure human--synthetic correspondence across respondents within each creative and are Fisher-$z$ aggregated.
\textbf{(a)} Engagement, click, and conversion fidelity across L1--L4.
\textbf{(b)} Fidelity changes under behavioral-information ablations, for all responses and intentions only.
\textbf{(c)} Construct-level gains from behavioral grounding (L3--L2).
Bars in (b)--(c) show creative-bootstrap 95\% CIs.
}
\label{fig:E1}
\end{figure*}

We first ask what respondent information, and how much of it, is needed to capture between-person variation in individual-level simulation. We compare the four cumulative persona layers defined in \S\ref{sec:persona}, holding the creative, elicitation procedure, and simulator fixed.

\paragraph{Behavioral grounding accounts for the largest gain in individual fidelity.}
Individual fidelity across the three behavioral intentions follows an L1 $<$ L2 $\ll$ L3 $\approx$ L4 pattern (Figure~\ref{fig:E1}a). With demographics alone, correlations remain low across engagement, click, and conversion intentions ($r=.037$--$.127$); adding respondent-reported behavioral attributes at L3 raises them to $.423$--$.555$. Adding the L4 story yields little further change ($r=.395$--$.551$). The same pattern extends across all ten measured constructs (Table~\ref{tab:overall_individual_fidelity}): Fisher-aggregated correlation increases from $r=.065$ at L2 to $.399$ at L3, while NMAE decreases from $23.61\%$ to $20.23\%$ and CCC increases from $.030$ to $.266$. L4 again provides no further improvement. These results indicate that demographic information provides limited signal about between-person differences, while respondent-reported behavioral information accounts for the main fidelity gain.

\begin{table}[t]
\centering
\fontsize{8}{9}\selectfont
\caption{Individual-level fidelity across persona layers, aggregated across all measured constructs. Metrics are Fisher-aggregated Pearson $r$, NMAE, and CCC.}
\label{tab:overall_individual_fidelity}
\begin{tabular}{lccc}
\toprule
\textbf{Layer} &
\textbf{Fisher-aggregated $r$ $\uparrow$} &
\textbf{NMAE (\%) $\downarrow$} &
\textbf{CCC $\uparrow$} \\
\midrule
L1 & 0.002 & 22.75 & -0.001 \\
L2 & 0.065 & 23.61 & 0.030 \\
L3 & \textbf{0.399} & \textbf{20.23} & \textbf{0.266} \\
L4 & 0.396 & 20.64 & 0.255 \\
\bottomrule
\end{tabular}
\end{table}

\paragraph{Behavioral grounding requires respondent-specific human data.}
One possible explanation for the L3 gain is that the behavioral attributes need not be collected from respondents: the LLM may be able to infer them from L1--L2, or may benefit simply from the additional context. We therefore run four ablations: LLM-inferred L3, wrong-person L3, shuffled L3, and token-matched irrelevant L3 (Appendix~\ref{app:E1}). As shown in Figure~\ref{fig:E1}b, L3 attributes inferred from L1--L2 do not improve over L2 ($\Delta r=-.027$, 95\% CI $[-.070,.016]$), whereas the respondent-reported L3 attributes outperform inferred L3 by $\Delta r=.360$ ($[.298,.419]$). Replacing the matched attributes with wrong-person, shuffled, or irrelevant information similarly reduces fidelity by $.435$, $.427$, and $.361$, respectively. The L3 gain therefore depends on behavioral information reported by the target respondent and is not recovered by LLM inference from the available demographic and contextual information.

\paragraph{Behavioral grounding contributes unevenly across the response process.}
We next localize the L2-to-L3 improvement across tested constructs (Figure~\ref{fig:E1}c; full construct-level results in Appendix~\ref{app:E1}). Gains are largest for appraisal ($\Delta r=.389$) and intention ($.421$), compared with perception ($.223$) and interpretation ($.003$). Perceived relevance shows the largest appraisal gain, while all three downstream intentions improve substantially. The pattern is consistent with behavioral information becoming more informative for responses that depend on how a respondent evaluates and acts on the creative stimuli.

\subsection{RQ2: Intermediate Process Fidelity}
\label{sec:E2}

\begin{figure*}[t]
\centering
\includegraphics[width=\textwidth]{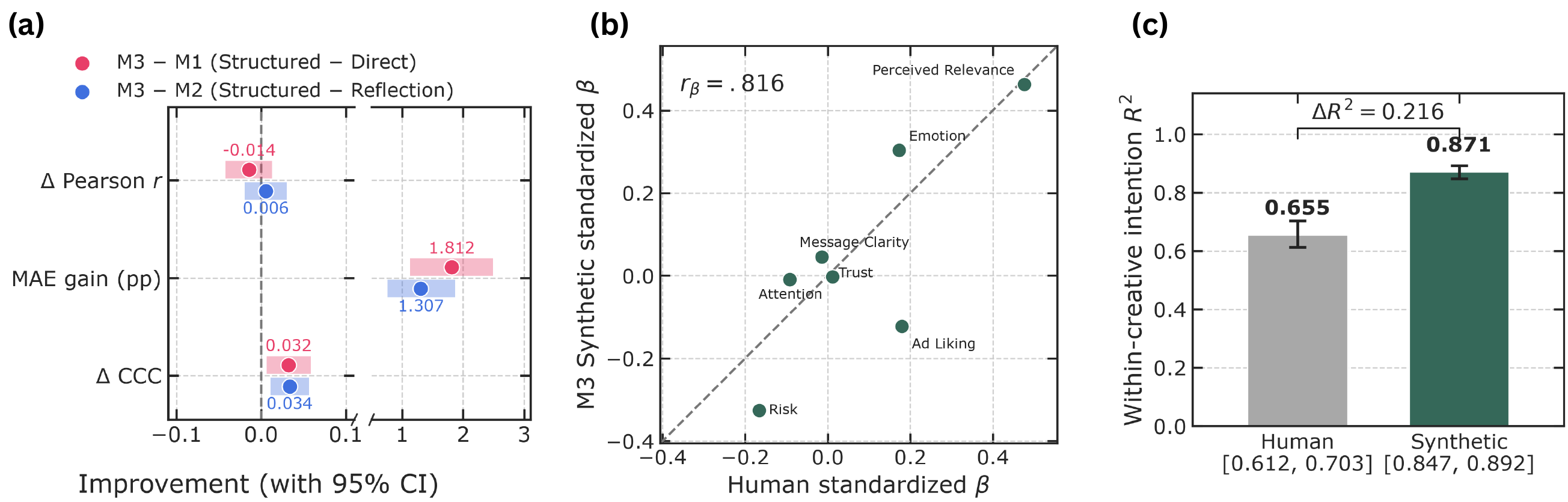}
\caption{
\textbf{Intermediate-process fidelity.}
\textbf{(a)} Changes in intention fidelity under structured elicitation (M3) relative to direct elicitation (M1) and unstructured reflection (M2).
\textbf{(b)} Human versus synthetic relationships between the seven intermediate constructs and overall intention under M3; points show standardized regression coefficients and the dashed line denotes equality.
\textbf{(c)} Intermediate--outcome coupling under M3, measured by within-creative $R^2$ for overall intention.
Bars in (a) and (c) show 95\% CIs.
}
\label{fig:E2}
\end{figure*}

Agreement on behavioral intention alone does not establish that a simulator reproduces how people respond to a creative: similar intentions can arise from different patterns of perception, interpretation, and appraisal. We therefore ask what modeling these intermediate responses adds to outcome fidelity and process diagnosis.
We test this through the intermediate-process ablation (M1–M3) defined in \S\ref{sec:simulation}, using L3, the best-performing persona representation from the previous experiment, to isolate theory-informed process elicitation from direct elicitation and generic reflection.



\paragraph{Structured elicitation modestly improves absolute agreement.}
Structured elicitation modestly reduces absolute error, while leaving individual-level correlation essentially unchanged (Figure~\ref{fig:E2}a). Relative to direct elicitation, it reduces intention MAE by 1.81 points on the 0--100 scale (95\% CI $[1.13,2.49]$) and increases CCC by $.032$, with little change in Pearson $r$ ($\Delta r=-.014$). Relative to unstructured reflection, the MAE reduction is 1.31 points ($[.76,1.87]$), with a $.034$ increase in CCC and little change in Pearson $r$ ($\Delta r=.006$). Generic reflection alone reduces MAE by $.51$ points without improving CCC or Pearson correlation. 

\paragraph{Intermediate constructs capture the broad pattern of human response relationships.}
The intermediate constructs relate to downstream intention similarly in human and synthetic responses. Using the composite of engagement, click, and conversion intentions as overall intention, we regress overall intention on the same seven standardized constructs after removing creative-level means. The resulting coefficient patterns show substantial correspondence between human and synthetic responses ($r_{\beta}=.816$, 95\% CI $[.690,.887]$; Figure~\ref{fig:E2}b). Perceived relevance is the strongest positive association in both humans ($\beta=.476$) and synthetic responses ($.463$), while perceived risk is negative in both ($-.166$ and $-.325$). Zero-order relationships show the same direction for all seven constructs (Appendix~\ref{app:E2}).

\begin{figure}[t]
    \centering
    \includegraphics[width=0.8\linewidth]{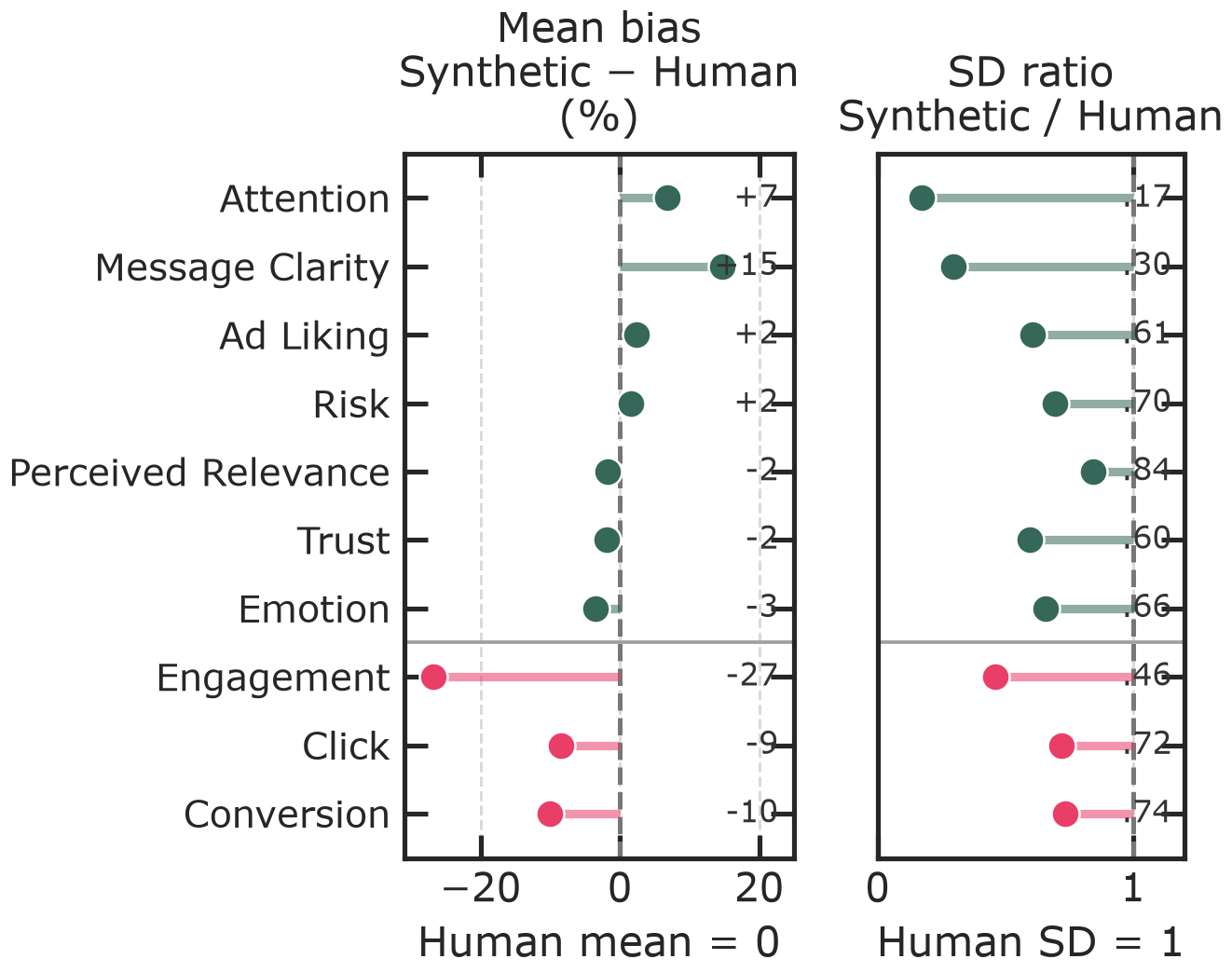}
    \caption{Population-level distortions relative to matched human responses. Mean bias and synthetic-to-human SD ratios across response measures.}
    \label{fig:e3_raw_distortion}
\end{figure}

\paragraph{Synthetic responses exhibit tighter intermediate--outcome coupling.}
The broad correspondence in coefficient patterns coexists with substantially stronger coupling in synthetic responses. The same seven constructs explain more within-creative variation in synthetic than human intentions ($R^2=.871$ vs.\ $.655$; $\Delta R^2=.216$, 95\% CI $[.169,.258]$; Fig.~\ref{fig:E2}c). The gap persists across engagement, click, and conversion intentions and under an alternative pooled regression specification (Appendix~\ref{app:E2}). Greater multicollinearity among several synthetic appraisal constructs further indicates a more tightly coupled response representation.

\begin{figure*}[t]
    \centering
    \includegraphics[width=0.95\linewidth]{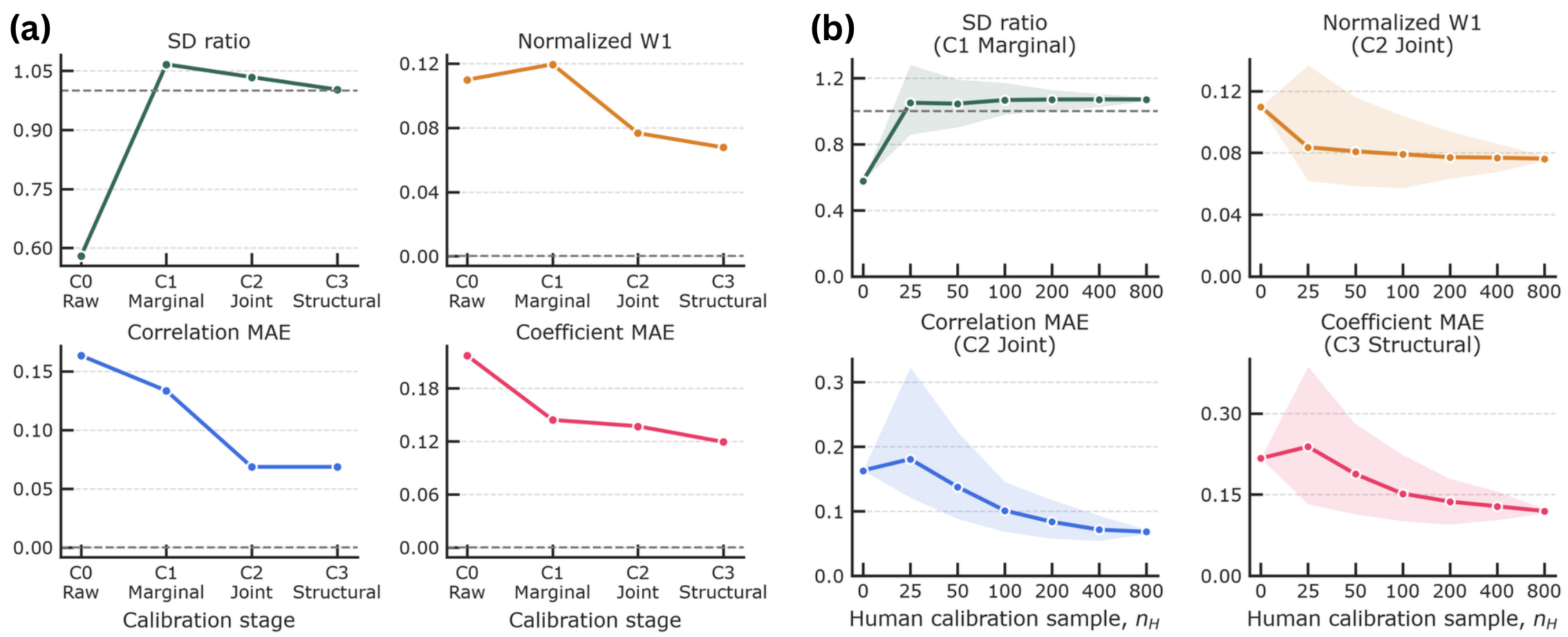}
    \caption{\textbf{Population fidelity across calibration stages and human-data budgets.}
    (a) Population-fidelity metrics across C0--C3 using $n_H=800$ calibration respondents. 
    The SD ratio targets $1$; normalized Wasserstein-1 ($W_1$), correlation MAE, and coefficient MAE target $0$.
    (b) The same metrics across human calibration sample sizes. Lines show medians across repeated calibration samples, with shaded regions indicating calibration-resampling variability.}
    \label{fig:E3}
\end{figure*}

\subsection{RQ3: Population Fidelity and Human Calibration}
\label{sec:E3}

Having examined individual and process fidelity, we next evaluate population fidelity and the extent to which remaining discrepancies can be corrected with human calibration data.

\paragraph{Raw synthetic populations exhibit mean shifts and variance compression.}

We begin with L3 simulations, the highest-fidelity persona representation identified in \S\ref{sec:E1}. Before calibration, the synthetic population differs systematically from matched human responses (Figure~\ref{fig:e3_raw_distortion}). Mean bias varies across constructs, while dispersion is consistently compressed, with an average synthetic-to-human SD ratio of $0.579$.

\paragraph{Calibration repairs different population discrepancies unevenly.}

We apply the calibration sequence defined in \S\ref{sec:evaluation} to L3 simulations and evaluate each stage on the same respondent-disjoint holdout. As Figure~\ref{fig:E3}a shows, C1 largely corrects under-dispersion, moving the synthetic-to-human SD ratio from $0.579$ to $1.067$, although normalized $W_1$ increases slightly from $0.110$ to $0.119$. C2 improves dependence structure, reducing correlation MAE from $0.133$ to $0.068$ and $W_1$ to $0.077$. C3 further reduces intermediate--outcome coefficient MAE from $0.137$ to $0.119$, compared with $0.217$ at C0, while leaving the calibrated dependence structure unchanged by design. These population-level corrections do not translate into greater individual fidelity: respondent-level Pearson agreement changes from $r=.452$ at C0 to $.426$ at C3.

\paragraph{Population properties differ in their human-data requirements.}

We vary the human calibration sample from $n_H=25$ to $800$ while evaluating against the same held-out population (Figure~\ref{fig:E3}b). Dispersion approaches the human target with the smallest calibration samples and remains stable thereafter. Correlation MAE declines from approximately $0.18$ at $n_H=25$ to $0.08$ at $n_H=200$, with smaller gains beyond this point. Coefficient MAE similarly decreases from approximately $0.24$ to $0.14$ over this range and reaches $0.11$ at $n_H=800$. Normalized $W_1$ changes comparatively little with calibration size, while its resampling variability narrows. Under an 80\% recovery criterion, the median curve reaches this level at $n_H=25$ for dispersion and $n_H=200$ for both correlation and coefficient error (Appendix~\ref{app:E3}). Creative-disjoint evaluations further assess whether these corrections transport to unseen stimuli (Appendix~\ref{app:E3}).

\section{External Validation with Forced-Choice A/B Tests}
\label{sec:E4}

We further test whether individual fidelity in single-creative evaluation transfers to comparative creative choice. Using the same respondents and creatives as the original evaluation, 706 respondents contributed 1,925 forced-choice judgments across 38 creative pairs. For each pair $(A,B)$, we derive a rating-based ordering from mean click intention,
\begin{equation}
    \hat{c}_{AB}
    =
    \arg\max_{c \in \{A,B\}} \bar{y}_{c},
\end{equation}
and compare it with the observed human-majority choice.

\paragraph{Individual fidelity gains do not transfer to pairwise preference ordering.}
Because many creative pairs receive nearly even human preferences, we focus on the 12 pairs with a clear human majority, whose bootstrap 95\% confidence intervals exclude 50\%. On these pairs, rating-based creative ordering agrees with the observed human-majority choice for 58.3\% of pairs using L2 and remains at 58.3\% with L3. Thus, the large L2-to-L3 improvement in respondent-level fidelity observed in single-creative evaluation does not produce a corresponding improvement in comparative preference ordering. Results across all pairs, persona layers, and both models are reported in Appendix~\ref{app:E4}.

\paragraph{Single-creative and comparative evaluations emphasize different cues.}
Exploratory coding suggests that the two tasks draw attention to different aspects of evaluation. In single-creative explanations, the most common themes concern feature-triggered curiosity (46.0\%), personal relevance and utility (35.2\%), and price or value (32.7\%). Forced-choice explanations instead most often emphasize clarity and informativeness (50.6\%), visual design (30.7\%), and engagement or narrative (27.4\%). Because the two tasks were coded with task-specific taxonomies, these frequencies are descriptive rather than directly matched category comparisons (Appendix~\ref{app:E4}). The pattern is consistent with evaluability research showing that separate and joint evaluation can make different attributes salient \citep{hsee1996evaluability}, and provides one possible explanation for why behavioral grounding improves single-creative fidelity without a corresponding gain in pairwise ordering.

\section{Discussion and Conclusion}
\label{sec:discussion}

Our results distinguish three roles for human data in synthetic audience simulation. Respondent-specific behavioral information grounds individual differences, intermediate measures make response processes observable, and human samples calibrate population-level statistics. These roles are complementary: fidelity at one level does not guarantee fidelity at another. By studying all three within the same matched human--synthetic setting, \textsc{MarketingSynth} provides a framework for determining what human evidence is needed for a given simulation objective.

\paragraph{Relevant human information matters more than persona richness.}
Recent work has enriched synthetic personas with interviews, behavioral histories, and generated profiles \citep{park2024generative,wang2025deeppersona,lu2026multiturn}. Our results distinguish additional persona content from respondent-specific signal. Self-reported behavioral attributes produce the largest gain in individual fidelity, whereas an LLM-generated story adds little further improvement; ablations further show that the gain depends on information tied to the target respondent. This finding complements work emphasizing task-relevant conditioning \citep{ye2026metapersona,netzer2026synthetic} and suggests prioritizing compact, reusable behavioral information over increasingly elaborate generated personas. Such information could potentially be obtained from surveys, prior interactions, interviews, or behavioral records; future work can compare the fidelity and collection costs of these sources.

\paragraph{Human calibration requirements depend on the population property being recovered.}
Prior work uses human samples to align synthetic populations or correct population estimates \citep{hu2025population,krsteski2026valid,shi2026bacon}. We extend this view by separating marginal distributions, cross-construct dependence, and intermediate--outcome relationships as calibration targets. Dispersion can be corrected with relatively small human samples, while higher-order relationships benefit from more human evidence. Evaluation on held-out respondents and creatives further shows that transport depends on the property being calibrated. Human data budgets should therefore be allocated according to the population statistics that downstream analysis needs to preserve.

\paragraph{Fidelity should be evaluated for the response and task being simulated.}
Intermediate measures reveal that synthetic responses capture broad human intermediate--outcome relationships while exhibiting tighter internal coupling, a discrepancy that final outcomes alone would not expose. The forced-choice study provides a complementary boundary across tasks: behavioral grounding improves single-creative fidelity without a corresponding gain in pairwise creative ordering, while exploratory explanations suggest that the two tasks emphasize different evaluative cues \citep{hsee1996evaluability}. Process relationships, absolute evaluations, and comparative choices therefore provide distinct tests of synthetic audiences. The appropriate form and amount of human evidence depend on what the synthetic audience is intended to reproduce.

\section*{Limitations}

Our findings should be interpreted within the scope of the grounding, calibration, and evaluation settings studied here. First, behavioral grounding is based on respondent-reported attributes; whether behavioral traces or other observational sources provide comparable individual-level signal remains to be established. Second, calibration is evaluated on held-out respondents and unseen creatives within the studied domains. While marginal corrections transport relatively well across creatives, higher-order relationships are less stable under creative shift, so broader transport across populations or domains requires separate validation. Third, our evaluation includes both image and video creatives but does not distinguish modality-specific fidelity. The reported results therefore apply to the combined creative set, while differences between static and temporal stimuli remain to be characterized. Finally, the forced-choice study shows that fidelity is conditional on the evaluation task: correspondence in single-creative responses does not imply comparable fidelity in pairwise preference. These boundaries delimit where the reported fidelity estimates and calibration requirements apply.

\section*{Ethical Considerations}

The human-subject study was approved by our institutional review board, and all participants provided informed consent, including consent for the collection of spoken responses. Participants were recruited through Prolific and compensated at approximately \$12 per hour. Survey records were de-identified before analysis, and no directly identifying information was provided to the simulation models. Respondent-level data used in the analysis consist of anonymized numerical responses and coded choices. Persona examples are de-identified and presented without links to individual survey records.

Synthetic audiences can reproduce some aspects of human responses while introducing distortions at others, as reflected in the differences we observe across individual, process, and population fidelity and in the limited transfer to comparative preference. These findings support using synthetic audiences as a complement to human research with validation appropriate to the intended use. Applications involving decisions about individuals or populations should therefore assess the relevant fidelity targets against human evidence rather than assume that correspondence at one level or task transfers to another.


\bibliography{custom}

\appendix

\section{Experimental Details}
\label{app:experimental}

\subsection{Human Subject Study}
\label{app:survey}

\subsubsection{Recruitment and Eligibility}
Participants were recruited through Prolific using study-specific eligibility criteria intended to approximate the audiences of the selected advertisements. Basic requirements included being at least 18 years old, English fluency, and access to a working microphone. Additional filters covered country of residence, student status, employment, or creative interests, depending on the study. Recruitment used a targeted, non-probability online panel, with compensation set at approximately \$12 per hour. Participants provided informed consent for participation and audio recording before completing the survey in Qualtrics.

\begin{figure}[t]
    \centering
    \setlength{\fboxsep}{0pt}
    \setlength{\fboxrule}{0.5pt}
    \fbox{\includegraphics[width=0.98\linewidth]{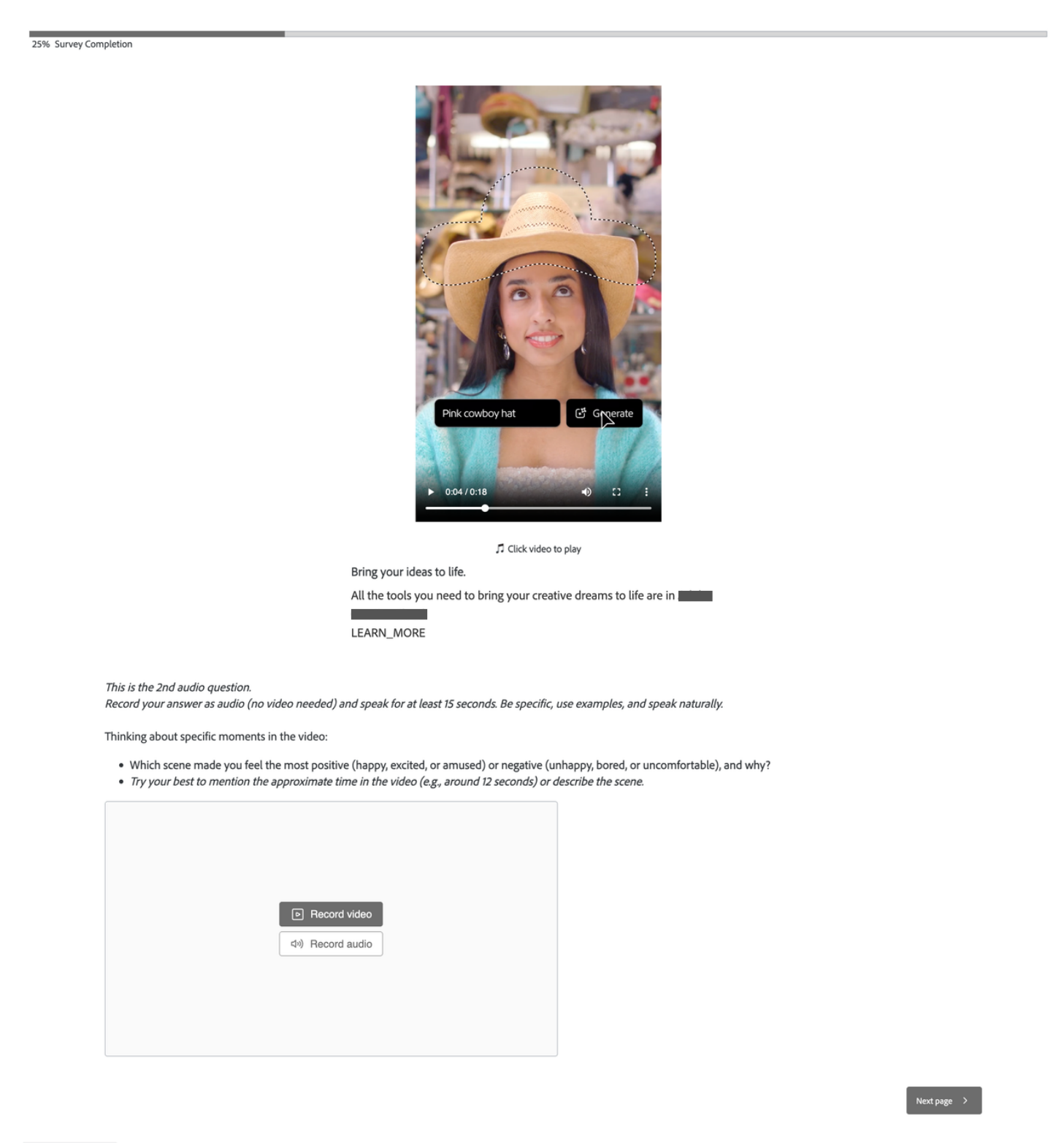}}
    \caption{\textbf{Single-creative evaluation interface.}
    Participants viewed one image or video creative and completed the corresponding evaluation sequence.}
    \label{fig:single_creative_screenshot}
\end{figure}

\begin{figure}[t]
    \centering
    \setlength{\fboxsep}{0pt}
    \setlength{\fboxrule}{0.5pt}
    \fbox{\includegraphics[width=0.98\linewidth]{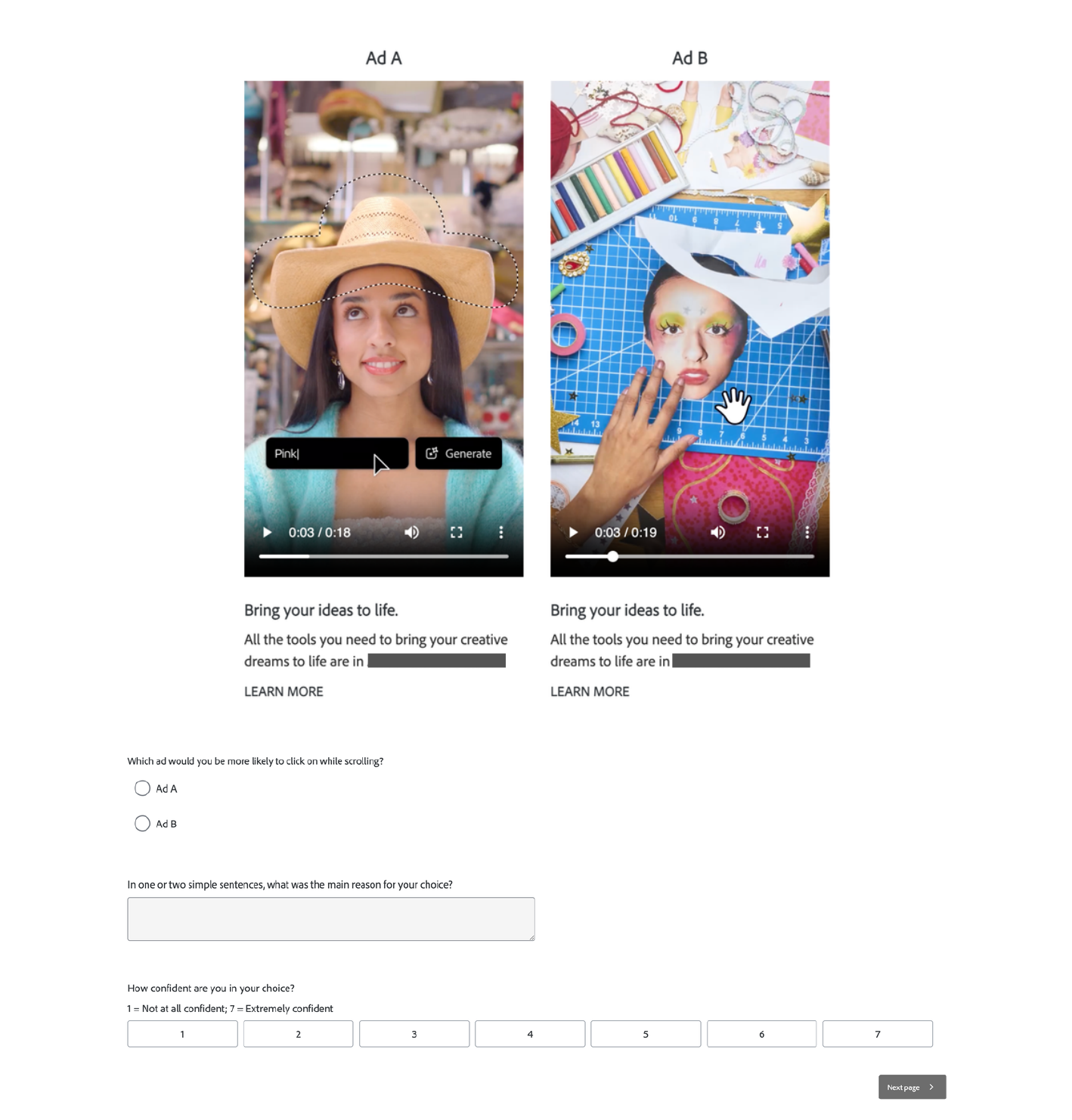}}
    \caption{\textbf{Forced-choice comparison interface.}
    Participants compared two creatives and selected the one they would be more likely to click.}
    \label{fig:ab_test_screenshot}
\end{figure}

\begin{figure}[t]
    \centering
    \setlength{\fboxsep}{0pt}
    \setlength{\fboxrule}{0.5pt}
    \fbox{\includegraphics[width=0.98\linewidth]{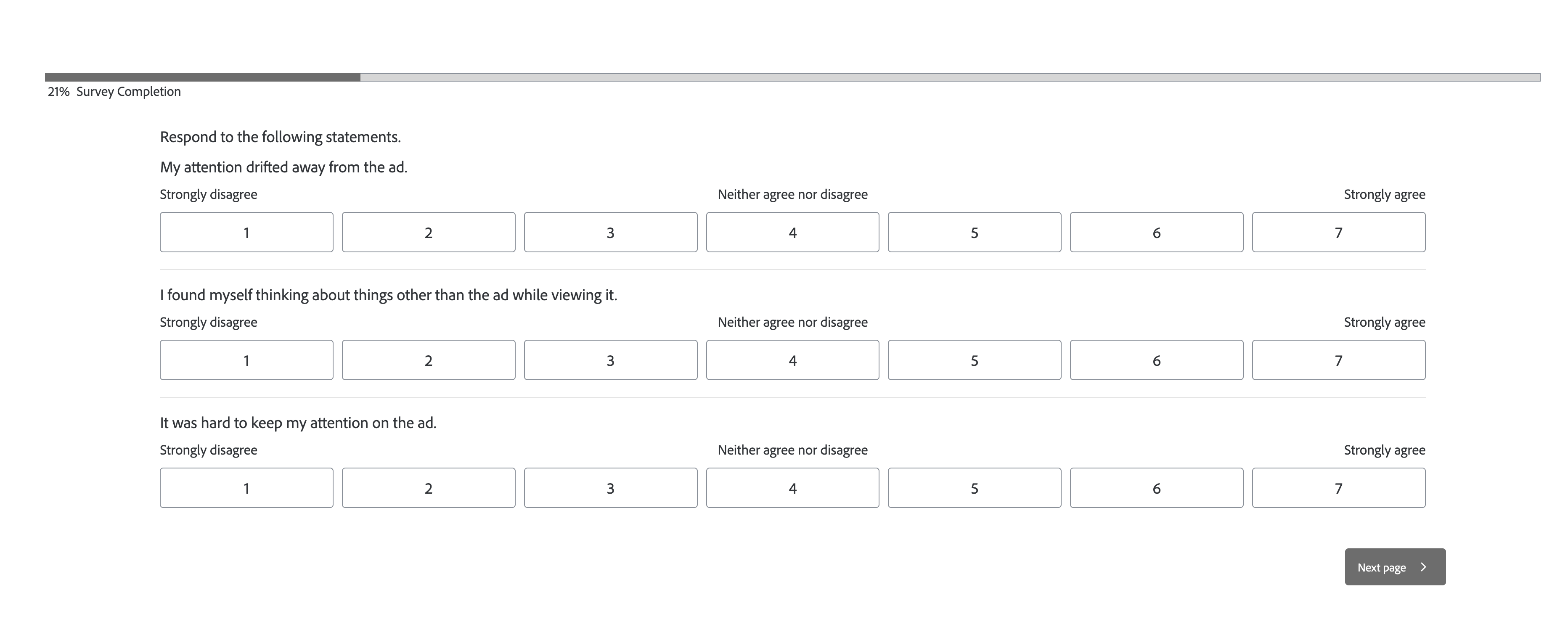}}
    \caption{\textbf{Structured response interface.}
    Participants reported intermediate responses using rating scales and behavioral intentions using 0--100 likelihood sliders.}
    \label{fig:scales_screenshot}
\end{figure}

\subsubsection{Study Procedure and Assignment}
After providing informed consent, completing a microphone check, and answering screening questions, participants evaluated one focal creative in each single-creative survey session. Open-ended spoken responses were used to capture participants’ reactions to the creative, following prior work on integrating verbal protocols with online surveys \cite{ristow2024vois}. These spoken responses were interleaved with ratings of intermediate constructs and behavioral intentions. When an A/B comparison task was included, participants subsequently viewed two creatives and reported their preference, provided an explanation for their choice, and rated their confidence in that choice. Most remaining personal-profile questions were administered after the creative-evaluation tasks.

\subsubsection{Sample Composition and Data Cleaning}
The cleaned dataset contained 1,051 survey records from 980 unique respondents, spanning 17 countries. Cleaning excluded submissions shorter than 300 seconds and those with missing or invalid Prolific IDs. Repeated participation across studies was linked by Prolific ID, and repeated evaluations of the same creative were averaged for respondent-level analyses. Nine negatively worded items were reverse-coded. Audio transcripts and written explanations were lightly cleaned while preserving their meaning and retaining the original text.

\subsubsection{Survey Interface}
\label{app:survey_interface}

Creatives were presented as embedded images or playable videos in Qualtrics. Participants provided open-ended spoken responses through an audio-recording interface and numerical responses using rating scales and sliders. Figure~\ref{fig:single_creative_screenshot} shows the single-creative evaluation interface, Figure~\ref{fig:ab_test_screenshot} shows the forced-choice comparison, and Figure~\ref{fig:scales_screenshot} illustrates the structured response measures.

\subsection{Measures and Persona Information}
\label{app:measures}

\subsubsection{Response Measures}

The single-creative surveys contain 28 numerical items aggregated into seven intermediate constructs and three behavioral intentions. Item wording is consistent across the 39 single-creative survey versions. Items were adapted to the advertising and product-evaluation context from the sources shown in Table~\ref{tab:response-measures}; citations indicate construct and item provenance rather than verbatim adoption of the original scales. Items marked (R) are reverse-coded before aggregation.

\begin{table*}[t]
\centering
\fontsize{9}{9}\selectfont
\caption{Response measures used in the single-creative surveys. Items marked (R) are reverse-coded.}
\label{tab:response-measures}
\begin{tabular}{>{\raggedright\arraybackslash}p{0.12\linewidth} >{\raggedright\arraybackslash}p{0.52\linewidth} >{\centering\arraybackslash}p{0.07\linewidth} >{\raggedright\arraybackslash}p{0.15\linewidth}}
\toprule
\textbf{Construct} & \textbf{Item} & \textbf{Scale} & \textbf{Source} \\
\midrule
Attention & My attention drifted away from the ad. (R) & 1--7 & \citet{busselle2009measuring} \\
& I found myself thinking about things other than the ad while viewing it. (R) & 1--7 & \\
& It was hard to keep my attention on the ad. (R) & 1--7 & \\
\addlinespace
Emotion & Valence (pleasure): How pleasant or unpleasant the segment felt. & 1--9 & \citet{bradley1994measuring} \\
& Arousal (energy): How calm or excited you felt inside. & 1--9 & \\
\addlinespace
Message Clarity & This ad was difficult to process. (R) & 1--7 & \citet{kostyk2021processing} \\
& This ad was difficult to read. (R) & 1--7 & \\
& This ad took a long time to process. (R) & 1--7 & \\
& This ad was difficult to understand. (R) & 1--7 & \\
\addlinespace
Ad Liking & I liked this ad. & 1--7 & --- \\
\addlinespace
Perceived Relevance & This product looks like it would be useful for my work. & 1--7 & \citet{davis1989perceived} \\
& This product looks like it would help me get my work done better. & 1--7 & \\
& I'd want to learn more about this product. & 1--7 & \\
& I'd consider trying this product. & 1--7 & \\
& The message in this ad was important to me. & 1--7 & \citet{celsi1988role} \\
& This ad had nothing to do with me or my needs. (R) & 1--7 & \\
& This fits what I'm trying to accomplish in my work. & 1--7 & \citet{kruglanski2018theory} \\
& The way this product is presented feels right for me. & 1--7 & \\
\addlinespace
Risk & I'm not sure this product would do everything I need. & 1--7 & \citet{featherman2003predicting} \\
& It might not be worth the subscription cost. & 1--7 & \\
& It might take more time to learn than it's worth. & 1--7 & \\
& Overall, committing to this product feels risky. & 1--7 & \\
\addlinespace
Trust & The claims in this ad are believable. & 1--7 & \citet{mackenzie1989empirical} \\
& I would trust this brand based on what I saw. & 1--7 &  \\
& This ad is probably exaggerating what the product can do. (R) & 1--7 &  \\
\addlinespace
Engagement Intention & How likely are you to like, comment, share, or engage with this ad while scrolling? & 0--100 &  \\
\addlinespace
Click Intention & How likely are you to click / tap to learn more? & 0--100 &  \\
\addlinespace
Conversion Intention & How likely are you to sign up for, subscribe to, or start using the product or service after seeing this? & 0--100 & \\
\bottomrule
\end{tabular}
\end{table*}

The 1--7 agreement items use anchors of ``Strongly disagree,'' ``Neither agree nor disagree,'' and ``Strongly agree'' at 1, 4, and 7. For Emotion, valence ranges from ``very unhappy, sad, or annoyed'' to ``very happy, pleased, or joyful,'' and arousal from ``very calm, relaxed, or sleepy'' to ``very excited, wide-eyed, or frantic,'' with 5 denoting the midpoint. The three intention measures use integer-valued 0--100 sliders.

The separate forced-choice task asks which of two ads the participant would be more likely to click while scrolling (Ad A or Ad B), followed by confidence on a 1--7 scale from ``Not at all confident'' to ``Extremely confident.'' Spoken reactions and open-ended explanations are collected separately and are not included in the numerical construct scores.

\subsubsection{Persona Attributes}

Table~\ref{tab:persona-attributes} summarizes the participant information used for persona construction. L2 contains demographic and contextual attributes, while L3 adds self-reported behavioral, experiential, and attitudinal information, including theoretically established dimensions such as domain experience, decision involvement, and prior product familiarity \citep{alba1987dimensions, zaichkowsky1985measuring}. Behavioral questions were adapted to the task context while preserving the same underlying dimensions across surveys. Profile values were retained in their reported form rather than converted to numerical scores; empty values were omitted, and distinct values reported by the same participant across records were retained rather than averaged. Recruitment criteria and generated persona narratives were maintained separately from participant-reported attributes.

\begin{table}[t]
\centering
\fontsize{9}{8}\selectfont
\caption{Participant attributes used in persona construction.}
\label{tab:persona-attributes}
\begin{tabular}{>{\raggedright\arraybackslash}p{0.22\linewidth} >{\raggedright\arraybackslash}p{0.66\linewidth}}
\toprule
\textbf{Layer} & \textbf{Attributes} \\
\midrule
L2: Profile & Age; gender; household income; education; industry; job title; organization size; current device; country. \\
\addlinespace
L3: Activity & Frequency of relevant work; frequency of AI use; recent tasks; tools used or tried. \\
\addlinespace
L3: Experience & Experience with relevant work; experience with AI-assisted workflows; prior familiarity with relevant tools. \\
\addlinespace
L3: Goals and constraints & Current goals; importance of tool choice; major constraints when choosing or using tools. \\
\addlinespace
L3: Prior attitudes & Baseline adoption intention; prior attitudes. \\
\bottomrule
\end{tabular}
\end{table}

\subsubsection{Scoring and Derived Measures}

Negatively worded agreement items are reverse-coded as $x^{*}=8-x$, after which multi-item constructs are computed as arithmetic means of their constituent items. Emotion is the mean of valence and arousal, while Perceived Relevance combines the eight items spanning interest, relevance, and goal alignment. Ad Liking and the three behavioral intentions retain their original single-item scores. Missing item responses are omitted when computing construct means, without imputation. For analyses requiring a summary behavioral outcome, Overall Intention is defined as the mean of Engagement, Click, and Conversion Intention. All construct scores otherwise retain their original response scales.

\subsection{Synthetic Audience Implementation}
\label{app:simulation}

\begingroup

\subsubsection{Persona Construction}

Personas are rendered as cumulative information layers. L1 provides a concise second-person description of the substantive target-audience criteria associated with the respondent. L2 adds demographic and contextual attributes, and L3 adds behavioral, experiential, goal, constraint, familiarity, and prior-attitude information. L4 further adds an approximately 100-word behavioral inference describing how the person tends to attend to advertising, judge relevance and value, consider further action, and experience skepticism or friction. L4 is generated independently from the structured L1--L3 profile using \texttt{gpt-5.5}; the focal creative, survey responses, and downstream outcomes are excluded from this generation step.


\begin{promptbox}{L4 generation prompt}
You are a consumer-behavior analyst. Given target campaign context and a structured profile of one real survey respondent, infer HOW this person tends to react to ads and evaluate creative or document tools. Do not merely restate demographics. Write a ~100-word second-person passage covering what catches attention, how relevance and value are judged, what encourages a click or further consideration, and what creates skepticism or friction. Infer only from supplied fields and invent no hard specifics. Present tense, natural voice. Output ONLY JSON: {"backstory": "<~100 words>"}.
\end{promptbox}

\subsubsection{Persona Ablation Controls}
\label{app:persona_controls}

We construct four controls to distinguish the contribution of respondent-specific behavioral information from demographic inference, additional persona content, and profile length. All controls replace the observed L3 attributes while holding the creative, simulator, elicitation procedure, and remaining persona information fixed.

\paragraph{LLM-inferred L3.}
We ask \texttt{gpt-5.5} to infer the same L3 fields from the information available at L1--L2. For each respondent, the model receives the target-audience description, demographic and contextual attributes, and the names of the L3 fields to be predicted. Observed L3 values, the focal creative, survey responses, and downstream outcomes are excluded. This condition tests whether the behavioral information supplied at L3 can be recovered by the LLM from the preceding persona layers.

\begin{promptbox}{L3 inference prompt}
You infer a structured behavioral profile for a marketing research control condition. Use only the supplied target-audience profile and demographic/contextual attributes. Do not claim certainty or invent identifying information. Return one JSON object with exactly the requested L3 keys; every value must be a concise string.
\end{promptbox}

\paragraph{Wrong-person L3.}
We replace the target respondent's complete L3 profile with the intact L3 profile of another respondent while retaining the target respondent's L1--L2 information. This control preserves the content and structure of a realistic behavioral profile while removing its correspondence with the target respondent.

\paragraph{Shuffled L3.}
We independently permute each L3 field across respondents, preserving the empirical values of each field while breaking both respondent correspondence and the joint structure of the original behavioral profiles. The shuffled assignment is repeated three times.

\paragraph{Irrelevant L3.}
We replace the observed L3 profile with neutral attributes unrelated to the behavioral constructs used in the study. The control is matched to L3 in field count and whitespace-token count, providing comparable additional persona context without respondent-relevant behavioral information. Fields describe incidental preferences and routines such as workspace lighting, preferred time of day, beverage temperature, and file-sorting preferences.

\subsubsection{Simulation Models and Settings}

The simulations use \texttt{gemini-3.8-flash} and \texttt{qwen3.8-27b}. Both models use temperature 1.0 for L1 and 0.3 for L2--L4, while the elicitation controls use temperature 0.3. Each respondent--creative--persona-layer combination receives one formal simulation. Images are supplied as high-detail image inputs and videos as native video inputs together with the associated ad text. Ground-truth performance outcomes are excluded from model inputs.

The models differ in survey administration. Gemini completes the survey sequentially in a persistent conversation, retaining earlier responses while withholding later questions until their corresponding step. Qwen receives the ordered survey sections in a single request and returns one JSON object containing all responses. Both models are instructed to follow the same item wording and response scales.

\subsubsection{Prompt Templates}

Persona information is supplied in the system message together with the survey instructions. The primary Gemini prompt explicitly treats the task as sequential, whereas Qwen receives the same ordered content in a single request.

\begin{promptbox}{Gemini system prompt}
You are simulating one real person's reaction to an advertisement, for a marketing research study. Embody the persona below completely -- react as that person would, grounded in their background, needs, situation, and constraints.

This is a multi-step survey: you will be asked a few questions in sequence, one step at a time, exactly as a survey respondent encounters them. Answer ONLY what each step asks -- do not look ahead. Stay consistent with your earlier answers and with the persona throughout. Some statements are negatively worded; read each carefully and give your honest agreement. At every step output ONLY a valid JSON object with exactly the requested keys.

PERSONA:
{persona}
\end{promptbox}

\begin{promptbox}{Qwen system prompt}
You are simulating one real person's reaction to an advertisement for a marketing research study. Embody the persona below completely and answer as that person would. Inspect the attached ad carefully. Complete the survey sections in the exact order shown, but return one JSON object only. Do not let later questions rewrite the spontaneous first reaction. Some statements are negatively worded; read each literally.

PERSONA:
{persona}
\end{promptbox}

\subsubsection{Elicitation Conditions}

Experiment~2 compares three elicitation procedures using the same L3 persona, creative, simulator, and downstream intention measures. M1 elicits the three behavioral intentions directly. M2 first elicits a generic free-form reflection and then administers the same intention items. M3 follows the full survey sequence, including open-ended reactions and the seven intermediate constructs, before the three intentions.

\begin{table}[t]
\centering
\caption{Elicitation conditions used in Experiment~2.}
\label{tab:elicitation-conditions}
\footnotesize
\begin{tabularx}{\columnwidth}{@{}>{\raggedright\arraybackslash}p{0.19\columnwidth}
  >{\raggedright\arraybackslash}p{0.45\columnwidth}
  >{\raggedright\arraybackslash}X@{}}
\toprule
\textbf{Condition} & \textbf{Information before intentions} & \textbf{Procedure} \\
\midrule
M1 & None & Direct intentions \\
M2 & Generic free-form reflection & Reflection $\rightarrow$ intentions \\
M3 & Open-ended probes and seven intermediate constructs & Full survey sequence \\
\bottomrule
\end{tabularx}
\end{table}

\begin{promptbox}{M2 generic reflection prompt}
Take a moment to reflect on this specific ad from your own point of view. Think freely about whatever seems important to you as you consider the ad and how you might respond to it.

Write a natural first-person reflection of roughly 80--120 words. Be concrete about this specific ad and consistent with the person you are portraying. Do not give numerical likelihood ratings yet.

Return ONLY a JSON object with exactly this key:
{"generic_reflection": "<your reflection>"}
\end{promptbox}

M3 uses the same ordered response sequence as the human survey. Open-ended probes precede the corresponding numerical measures, and the complete item wording and response scales are reported in Table~\ref{tab:response-measures}. In Gemini, the sequence is administered across successive turns; in Qwen, the complete ordered sequence is provided in a single request.

\endgroup

\subsection{Fidelity Metrics and Statistical Inference}
\label{app:metrics}

\subsubsection{Individual Fidelity}

Let $Y^H_{icm}$ and $Y^S_{icm}$ denote the matched human and synthetic responses for respondent $i$, creative $c$, and response measure $m$. Individual fidelity is evaluated within each creative--measure cell. Pearson correspondence is
\begin{equation}
r_{cm}=\operatorname{corr}_{i}\!\left(Y^H_{icm},Y^S_{icm}\right),
\end{equation}
with correlations aggregated across cells on the Fisher-$z$ scale. Response error is measured by normalized mean absolute error,
\begin{equation}
\operatorname{NMAE}_{cm}
=
\frac{1}{U_m-L_m}
\frac{1}{n_{cm}}
\sum_i
\left|Y^H_{icm}-Y^S_{icm}\right|,
\end{equation}
where $n_{cm}$ is the number of matched respondents and $[L_m,U_m]$ is the response range for measure $m$. Agreement is additionally assessed using Lin's concordance correlation coefficient,
{\small
\begin{equation}
\operatorname{CCC}_{cm}
=
\frac{2\sigma^{HS}_{cm}}
{(\sigma^H_{cm})^2+(\sigma^S_{cm})^2+(\mu^H_{cm}-\mu^S_{cm})^2},
\end{equation}
}
where $\mu^H_{cm}$ and $\mu^S_{cm}$ are the human and synthetic means, $(\sigma^H_{cm})^2$ and $(\sigma^S_{cm})^2$ are their variances, and $\sigma^{HS}_{cm}$ is their covariance across matched respondents.

\subsubsection{Process Fidelity}

Process fidelity compares standardized intermediate--outcome relationships between human and synthetic responses. Let $\mathcal{J}$ denote the seven intermediate constructs and $\mathcal{K}$ the three behavioral intentions. Separate regressions are estimated for each intention, and coefficient discrepancy is summarized as
\begin{equation}
E_{\beta}
=
\frac{1}{|\mathcal{J}||\mathcal{K}|}
\sum_{j\in\mathcal{J}}\sum_{k\in\mathcal{K}}
\left|\beta^S_{jk}-\beta^H_{jk}\right|.
\label{eq:app_coefficient_mae}
\end{equation}
The Experiment~2 specification centers responses within creative before standardization and coefficient estimation.

\subsubsection{Population Fidelity}

Let $\mathcal{M}$ denote the set of response measures. Marginal fidelity is summarized by the mean synthetic-to-human standard-deviation ratio
\begin{equation}
R_{\mathrm{SD}}
=
\frac{1}{|\mathcal{M}|}
\sum_{m\in\mathcal{M}}
\frac{s_m^S}{s_m^H},
\end{equation}
and normalized Wasserstein-1 distance
\begin{equation}
E_{W1}
=
\frac{1}{|\mathcal{M}|}
\sum_{m\in\mathcal{M}}
\frac{W_1(P_m^S,P_m^H)}{U_m-L_m}.
\end{equation}
Let $\mathcal{P}=\{(j,\ell):j,\ell\in\mathcal{J},\,j<\ell\}$ denote the unique pairs of intermediate constructs. Joint fidelity is
\begin{equation}
E_{\mathrm{corr}}
=
\frac{1}{|\mathcal{P}|}
\sum_{(j,\ell)\in\mathcal{P}}
\left|r^S_{j\ell}-r^H_{j\ell}\right|.
\end{equation}
Structural fidelity is summarized by $E_{\beta}$ in Equation~\ref{eq:app_coefficient_mae}. For population evaluation, predictors and intentions are standardized separately within the human and synthetic samples before coefficient estimation.

\subsubsection{Bootstrap and Uncertainty Estimation}

Experiments~1 and~2 use 2,000 paired creative-cluster bootstrap draws. Each draw samples creatives with replacement and retains all matched observations associated with each sampled creative; paired comparisons use the same sampled creatives across conditions. Reported 95\% intervals are percentile intervals over these bootstrap draws.

\subsection{Population Calibration}
\label{app:calibration}

\subsubsection{Calibration and Evaluation Split}

Calibration uses the complete-case matched L3 panel of 915 respondents. A fixed respondent-disjoint set of 100 respondents (105 respondent--creative observations) is held out from calibration, leaving 815 eligible respondents. The primary analysis uses 800 calibration respondents and evaluates all stages on the same held-out observations. C0 (Raw) denotes the untransformed L3 responses.

\subsubsection{C1: Marginal Calibration}

C1 fits an empirical quantile map separately for each response measure. For measure $m$, 201 equally spaced probabilities $p\in[0,1]$ define synthetic and human calibration quantiles $Q_m^S(p)$ and $Q_m^H(p)$. A synthetic response $x$ is transformed as
\begin{equation}
T_m(x)=Q_m^H\!\left(F_m^S(x)\right),
\end{equation}
using piecewise-linear interpolation between quantile knots. Repeated synthetic knots are collapsed, boundary values map to the corresponding endpoints, and transformed values are clipped to the legal response range.

\subsubsection{C2: Joint Calibration}

C2 starts from C1 and aligns dependence among the seven intermediate constructs. Let $\boldsymbol{\mu}_S,\boldsymbol{\Sigma}_S$ and $\boldsymbol{\mu}_H,\boldsymbol{\Sigma}_H$ denote the synthetic and human calibration means and covariance matrices after C1. The transformation is
\begin{equation}
\mathbf{X}_{C2}=(\mathbf{X}_{C1}-\boldsymbol{\mu}_S)\boldsymbol{\Sigma}_S^{-1/2}\boldsymbol{\Sigma}_H^{1/2}+\boldsymbol{\mu}_H.
\end{equation}
Symmetric matrix powers are obtained by eigendecomposition with eigenvalues floored at $10^{-8}$, followed by scale clipping.

\subsubsection{C3: Structural Calibration}

C3 adjusts each behavioral intention using its conditional relationship with the seven intermediate constructs. Separate OLS models fitted to human and C2 synthetic calibration responses yield conditional means $\widehat{m}_k^H$ and $\widehat{m}_k^S$. The adjustment is
\begin{equation}
\widehat{Y}_{C3,k}=\widehat{Y}_{C2,k}+\widehat{m}_k^H(\mathbf{X}_{C2})-\widehat{m}_k^S(\mathbf{X}_{C2}).
\end{equation}
The adjustment changes the fitted conditional mean while preserving the synthetic residual; the intermediate constructs remain unchanged.

\subsubsection{Human-Data Scaling Procedure}

For each $n_H\in\{25,50,100,200,400,800\}$, 200 creative-family-stratified calibration samples are drawn at the respondent level and evaluated on the same fixed held-out population. Results are summarized by the median and 2.5th--97.5th percentiles across calibration draws. For a lower-is-better error metric $q$, recovery relative to C0 and the human reference is
\begin{equation}
R_q(n_H)
=
\frac{E_{C0,q}-E_q(n_H)}
{E_{C0,q}-E_{H,q}}.
\end{equation}
The descriptive 80\% recovery threshold is the first tested $n_H$ for which the median satisfies $R_q(n_H)\geq0.8$.

\subsubsection{Creative-Disjoint Evaluation}

Calibration transport is evaluated using 10 repeated creative-disjoint splits constructed separately within the two product groups. Each split holds out 20\% of creatives within each group and uses 50 calibration respondents per group. No creative appears in both calibration and evaluation; respondent overlap is permitted because the analysis targets transport across stimuli.

\section{Additional Results}
\label{app:results}

\subsection{RQ1: Persona Grounding}
\label{app:E1}

\subsubsection{Full Persona Layer Results}

Table~\ref{tab:individual_fidelity} reports fidelity across all four persona layers, both aggregated across all ten response measures and separately for engagement, click, and conversion intentions. L3 provides the strongest overall performance across the three metrics, with small metric-specific exceptions.

\begin{table*}[t]
\centering
\fontsize{8}{8}\selectfont
\caption{Individual-level fidelity across persona layers. Overall rows aggregate all measured constructs; intention rows report engagement, click, and conversion separately. Pearson correlations are Fisher-$z$ averaged and transformed back. NMAE is expressed as a percentage of scale width. CCC is Lin's concordance correlation coefficient. Bold values indicate the best performance within each construct scope.}
\label{tab:individual_fidelity}
\vspace{0.5em}
\begin{tabular}{lcccc}
\toprule
\textbf{Construct scope} & \textbf{Layer} &
\textbf{Fisher-aggregated $r$ $\uparrow$} &
\textbf{NMAE (\% scale width) $\downarrow$} &
\textbf{CCC $\uparrow$} \\
\midrule

\multirow{4}{*}{All constructs}
& L1 & 0.002 & 22.75 & -0.001 \\
& L2 & 0.065 & 23.61 & 0.030 \\
& L3 & \textbf{0.399} & \textbf{20.23} & \textbf{0.266} \\
& L4 & 0.396 & 20.64 & 0.255 \\
\midrule

\multirow{4}{*}{Engagement Intention}
& L1 & 0.023 & 30.72 & 0.009 \\
& L2 & 0.037 & 32.85 & 0.007 \\
& L3 & \textbf{0.423} & \textbf{30.44} & \textbf{0.149} \\
& L4 & 0.395 & 31.98 & 0.116 \\
\midrule

\multirow{4}{*}{Click Intention}
& L1 & -0.005 & 28.71 & 0.002 \\
& L2 & 0.038 & 30.74 & 0.025 \\
& L3 & 0.479 & \textbf{24.11} & \textbf{0.350} \\
& L4 & \textbf{0.487} & 24.60 & 0.347 \\
\midrule

\multirow{4}{*}{Conversion Intention}
& L1 & -0.049 & 27.94 & -0.018 \\
& L2 & 0.127 & 28.90 & 0.073 \\
& L3 & \textbf{0.555} & \textbf{22.58} & \textbf{0.442} \\
& L4 & 0.551 & 23.54 & 0.399 \\
\bottomrule
\end{tabular}
\end{table*}

\subsubsection{Construct-Level Fidelity}

Table~\ref{tab:construct_fidelity} reports Pearson $r$, NMAE, and CCC separately for all ten measured constructs. The L2$\rightarrow$L3 improvement appears across most constructs and is largest for perceived relevance and the downstream intention measures, whereas message clarity changes little. L3 provides the best value for most construct--metric combinations, while L4 produces small and inconsistent changes.

\begin{table*}[t]
\centering
\small
\caption{Construct-level fidelity across information layers. Rows report all ten measured constructs in response-process order. Within each information layer, Pearson correlations are averaged across creatives on the Fisher-$z$ scale and transformed back; NMAE is expressed as a percentage of the construct's scale width; CCC is Lin's concordance correlation coefficient. Bold values indicate the best performance for each construct and metric.}
\label{tab:construct_fidelity}
\vspace{0.5em}

\resizebox{\textwidth}{!}{%
\begin{tabular}{lccc|ccc|ccc|ccc}
\toprule
& \multicolumn{3}{c}{\textbf{L1}}
& \multicolumn{3}{c}{\textbf{L2}}
& \multicolumn{3}{c}{\textbf{L3}}
& \multicolumn{3}{c}{\textbf{L4}} \\
\cmidrule(lr){2-4}
\cmidrule(lr){5-7}
\cmidrule(lr){8-10}
\cmidrule(lr){11-13}

\textbf{Construct}
& \textbf{$r$ $\uparrow$} & \textbf{NMAE $\downarrow$} & \textbf{CCC $\uparrow$}
& \textbf{$r$ $\uparrow$} & \textbf{NMAE $\downarrow$} & \textbf{CCC $\uparrow$}
& \textbf{$r$ $\uparrow$} & \textbf{NMAE $\downarrow$} & \textbf{CCC $\uparrow$}
& \textbf{$r$ $\uparrow$} & \textbf{NMAE $\downarrow$} & \textbf{CCC $\uparrow$} \\
\midrule

Attention
& -0.042 & 21.64 & -0.012
& -0.000 & 21.79 & -0.012
& \textbf{0.124} & \textbf{20.98} & \textbf{0.031}
& 0.119 & 21.15 & 0.028 \\

Emotion
& 0.035 & 17.29 & 0.014
& 0.075 & 17.73 & 0.030
& \textbf{0.388} & \textbf{15.51} & \textbf{0.270}
& 0.376 & 16.09 & 0.243 \\

Message clarity
& 0.054 & 20.99 & 0.010
& 0.091 & 20.82 & 0.009
& 0.093 & 20.47 & 0.021
& \textbf{0.138} & \textbf{19.62} & \textbf{0.037} \\

Ad liking
& -0.063 & 23.11 & -0.012
& 0.052 & 23.57 & 0.024
& \textbf{0.433} & \textbf{19.61} & \textbf{0.320}
& 0.416 & 20.25 & 0.313 \\

Perceived relevance
& 0.018 & 20.86 & -0.002
& 0.113 & 23.05 & 0.076
& \textbf{0.564} & \textbf{16.57} & \textbf{0.454}
& 0.563 & 17.01 & 0.447 \\

Risk
& 0.036 & 19.27 & 0.002
& 0.069 & 19.82 & 0.046
& \textbf{0.433} & \textbf{16.97} & \textbf{0.334}
& 0.430 & 17.01 & 0.326 \\

Trust
& -0.010 & 16.98 & -0.001
& 0.049 & 16.83 & 0.021
& \textbf{0.404} & \textbf{15.04} & 0.290
& 0.395 & 15.13 & \textbf{0.293} \\

Engagement intention
& 0.023 & 30.72 & 0.009
& 0.037 & 32.85 & 0.007
& \textbf{0.423} & \textbf{30.44} & \textbf{0.149}
& 0.395 & 31.98 & 0.116 \\

Click intention
& -0.005 & 28.71 & 0.002
& 0.038 & 30.74 & 0.025
& 0.479 & \textbf{24.11} & \textbf{0.350}
& \textbf{0.487} & 24.60 & 0.347 \\

Conversion intention
& -0.049 & 27.94 & -0.018
& 0.127 & 28.90 & 0.073
& \textbf{0.555} & \textbf{22.58} & \textbf{0.442}
& 0.551 & 23.54 & 0.399 \\

\bottomrule
\end{tabular}%
}
\end{table*}

\subsubsection{Behavioral Information Ablations}

We compare matched L3 with wrong-person, shuffled, irrelevant-persona, and LLM-inferred L3 controls. The wrong-person and shuffled conditions use a 600-person evaluation panel, while the irrelevant-persona condition uses a stratified 300-person subset. Each control is compared with the matched-L3 prediction for the same respondent--creative pair.

The irrelevant-persona control replaces the observed L3 attributes with neutral attributes matched on field count and whitespace-token count. The inferred-L3 control uses \texttt{gpt-5.5} to infer the L3 fields from the L1--L2 information while excluding observed L3 values, higher persona layers, creative information, and response outcomes from the prompt.
Table~\ref{tab:matched_profile_advantage} reports the resulting advantage of matched observed L3 over each control.

\begin{table}[t]
\centering
\small
\caption{Advantage of matched observed L3 over behavioral-profile ablations.
Each row compares the target respondent's observed L3 profile with the corresponding ablation.
$\Delta r$ and $\Delta\mathrm{CCC}$ are matched L3 minus ablation, while $\Delta\mathrm{MAE}$ is ablation minus matched L3, so positive values consistently indicate better performance with matched L3.}
\label{tab:matched_profile_advantage}
\setlength{\tabcolsep}{5pt}
\begin{tabular}{lccc}
\toprule
\textbf{Ablation} &
\makecell{\textbf{$\Delta r$}} &
\makecell{\textbf{$\Delta$MAE}} &
\makecell{\textbf{$\Delta$CCC}} \\
\midrule
Wrong person               & 0.435 & 4.839 & 0.276 \\
Shuffled fields            & 0.427 & 4.074 & 0.276 \\
Irrelevant / token-matched & 0.361 & 2.633 & 0.199 \\
Inferred L3                & 0.360 & 3.777 & 0.247 \\
\bottomrule
\end{tabular}
\end{table}

\subsubsection{Cross-Model Replication}

\begin{figure}[t]
    \centering
    \includegraphics[width=0.8\linewidth]{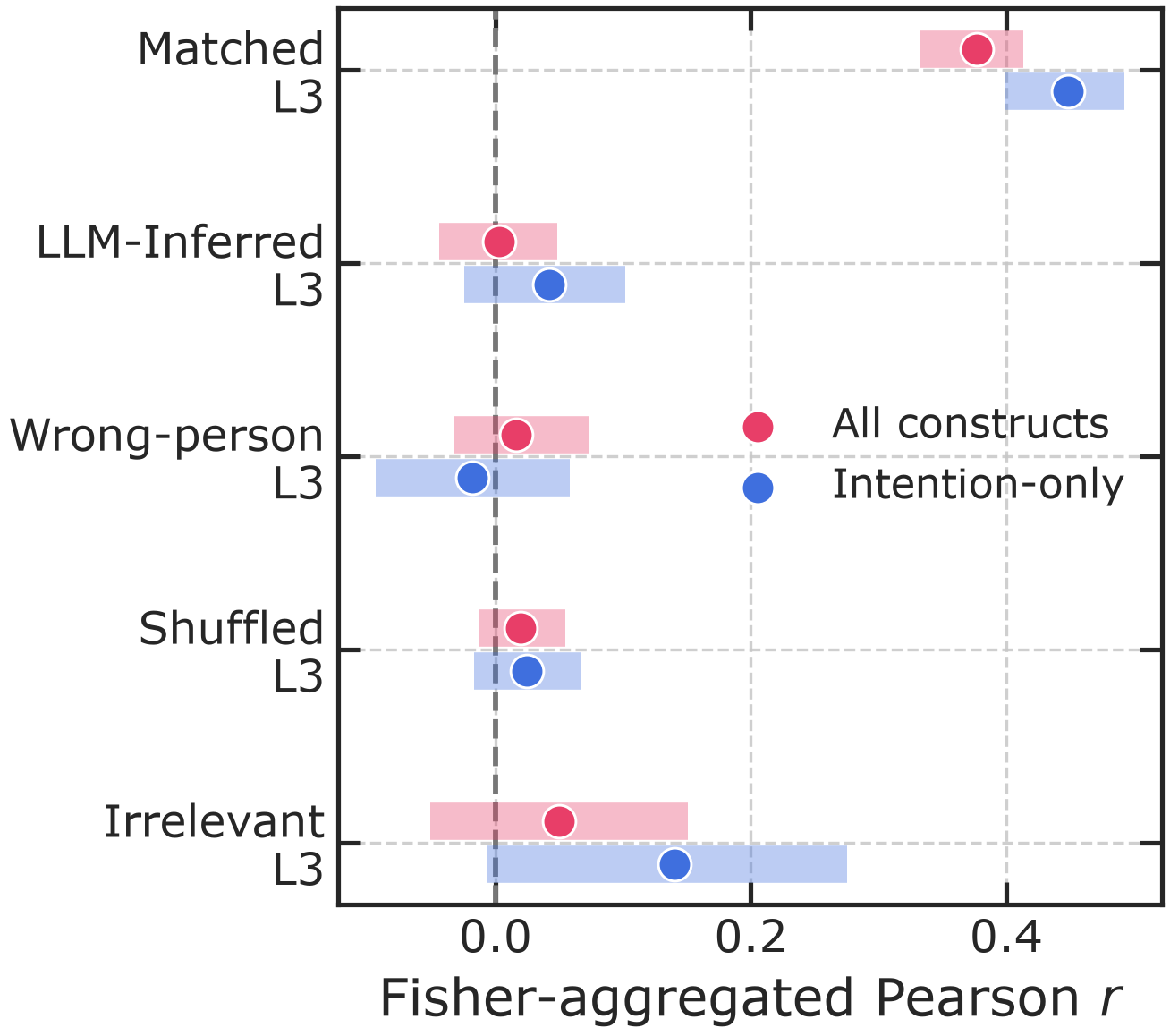}
    \caption{\textbf{\texttt{qwen3.8-27b}: fidelity across L3 profile conditions.}
Pearson fidelity is shown for all response measures and for the three behavioral intentions.}
    \label{fig:Qwen_E1_ablation}
\end{figure}

\begin{figure}[t]
    \centering
    \includegraphics[width=0.8\linewidth]{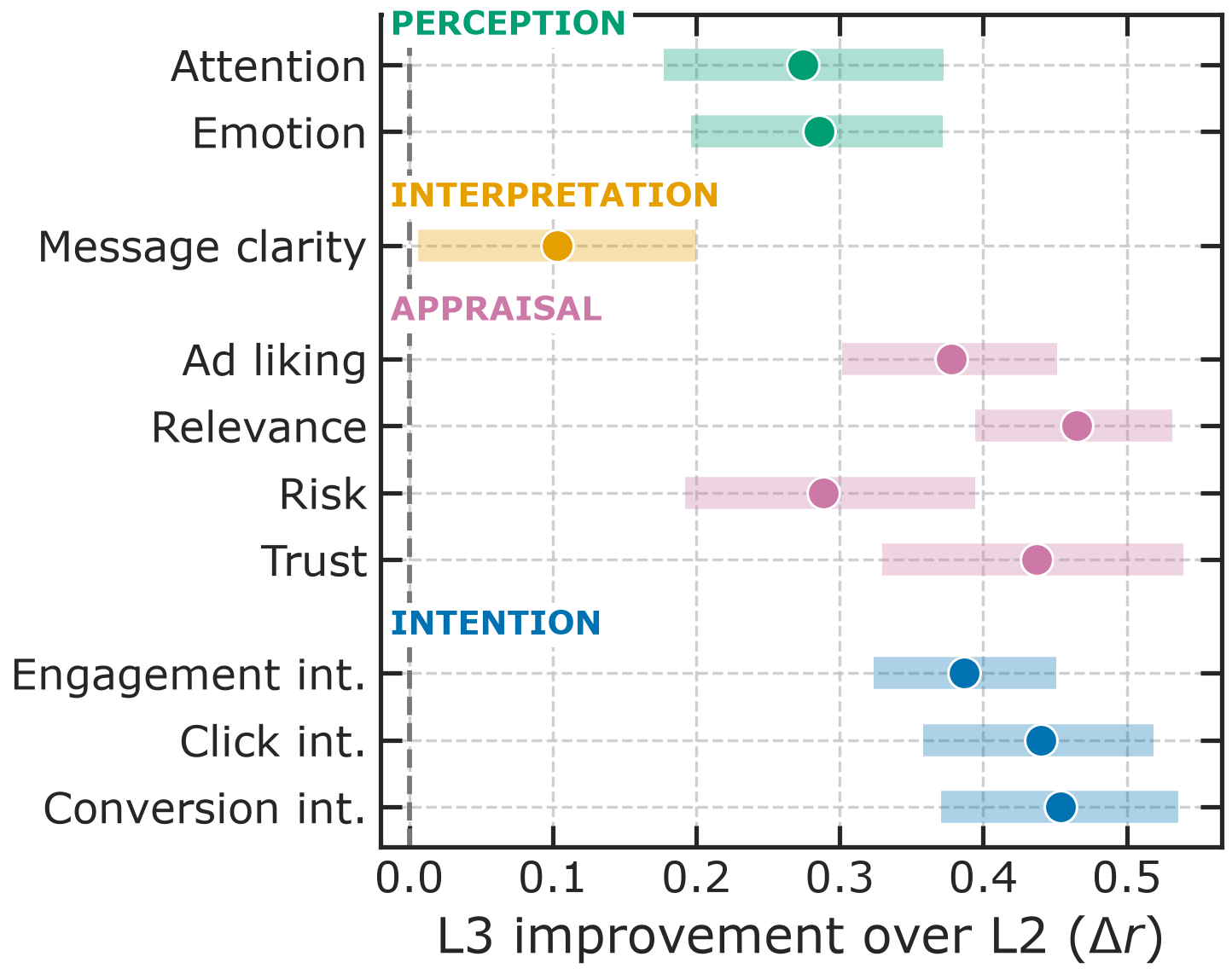}
    \caption{\textbf{\texttt{qwen3.8-27b}: construct-level L2--L3 fidelity gains.}
Points show changes in Fisher-aggregated Pearson correlation from L2 to L3; intervals show 95\% creative-bootstrap CIs.}
    \label{fig:Qwen_E1_construct}
\end{figure}

The \texttt{qwen3.8-27b} replication shows the same qualitative pattern as the primary Gemini analysis. Across all measured constructs, individual-level correlation increases from $r=.019$ at L2 to $.377$ at L3, while the three behavioral intentions increase from $r=-.029$--$.044$ to $.357$--$.498$. L4 provides no further gain, with intention correlations of $.302$--$.477$. The matched L3 profile also outperforms the wrong-person, shuffled, irrelevant, and LLM-inferred L3 controls by $\Delta r=.401$, $.398$, $.380$, and $.374$, respectively. Figures~\ref{fig:Qwen_E1_ablation} and~\ref{fig:Qwen_E1_construct} provide the corresponding profile-ablation and construct-level results.

\subsection{RQ2: Intermediate-Process Fidelity}

\label{app:E2}

\subsubsection{Full M1--M3 Results}

Table~\ref{tab:process_paired} reports paired differences between direct elicitation (M1), unstructured reflection (M2), and theory-structured elicitation (M3). Structured elicitation improves MAE and CCC relative to both comparison conditions, while changes in Pearson correspondence remain small. Construct-level results for M3 are summarized in Table~\ref{tab:structural_summary}.

\begin{table}[t]
\centering
\scriptsize
\caption{Paired method effects in the intermediate-process ablation. MAE improvement is expressed in percentage points; positive values indicate lower error for the first method in each comparison. Confidence intervals are obtained by resampling creatives. Bold values indicate effects whose 95\% CIs exclude zero.}
\label{tab:process_paired}
\setlength{\tabcolsep}{5pt}
\begin{tabular}{llrr}
\toprule
\textbf{Comparison} &
\textbf{Metric} &
\textbf{Effect} &
\textbf{95\% CI} \\
\midrule

\multirow{3}{*}{M3 \textminus{} M1}
& \textDelta{} Pearson \textit{r}
& \textminus0.014 & [\textminus0.042, +0.013] \\
& MAE improvement (pp)
& \textbf{+1.812} & \textbf{[+1.132, +2.490]} \\
& \textDelta{} CCC
& \textbf{+0.032} & \textbf{[+0.006, +0.059]} \\
\midrule

\multirow{3}{*}{M3 \textminus{} M2}
& \textDelta{} Pearson \textit{r}
& +0.006 & [\textminus0.019, +0.030] \\
& MAE improvement (pp)
& \textbf{+1.307} & \textbf{[+0.760, +1.868]} \\
& \textDelta{} CCC
& \textbf{+0.034} & \textbf{[+0.011, +0.056]} \\
\midrule

\multirow{3}{*}{M2 \textminus{} M1}
& \textDelta{} Pearson \textit{r}
& \textminus0.020 & [\textminus0.044, +0.006] \\
& MAE improvement (pp)
& \textbf{+0.505} & \textbf{[+0.136, +0.881]} \\
& \textDelta{} CCC
& \textminus0.001 & [\textminus0.018, +0.016] \\
\bottomrule
\end{tabular}
\end{table}

\subsubsection{Endpoint-Level Structural Correspondence}

Table~\ref{tab:structural_summary} extends the overall-intention analysis to engagement, click, and conversion intentions. Coefficient correspondence is strongest for click and conversion intention and weaker for engagement. Synthetic constructs explain more variance than human constructs for every endpoint.

\begin{table*}[t]
\centering
\fontsize{8}{8}\selectfont
\caption{Endpoint-level summary of structural correspondence between human and synthetic responses under the M3 theory-structured process.}
\label{tab:structural_summary}
\vspace{0.5em}

\begin{tabular}{lccccccc}
\toprule
\textbf{Endpoint} &
\textbf{$n$} &
\makecell{\textbf{Coefficient}\\\textbf{correspondence ($r$)}} &
\makecell{\textbf{Sign}\\\textbf{consistency}} &
\makecell{\textbf{Coefficient}\\\textbf{MAE}} &
\makecell{\textbf{Human}\\\textbf{$R^2$}} &
\makecell{\textbf{Synthetic}\\\textbf{$R^2$}} &
\makecell{\textbf{$R^2$ difference}\\\textbf{(Synthetic--Human)}} \\
\midrule

Overall Intention
& 966
& 0.816
& 0.571
& 0.109
& 0.655
& 0.871
& 0.216 \\

Engagement Intention
& 966
& 0.445
& 0.571
& 0.161
& 0.507
& 0.635
& 0.129 \\

Click Intention
& 966
& 0.862
& 0.429
& 0.124
& 0.611
& 0.849
& 0.238 \\

Conversion Intention
& 966
& 0.778
& 0.571
& 0.152
& 0.599
& 0.804
& 0.205 \\

\bottomrule
\end{tabular}
\end{table*}



\subsubsection{Cross-Model Replication}

\begin{figure}[t]
    \centering
    \includegraphics[width=0.8\linewidth]{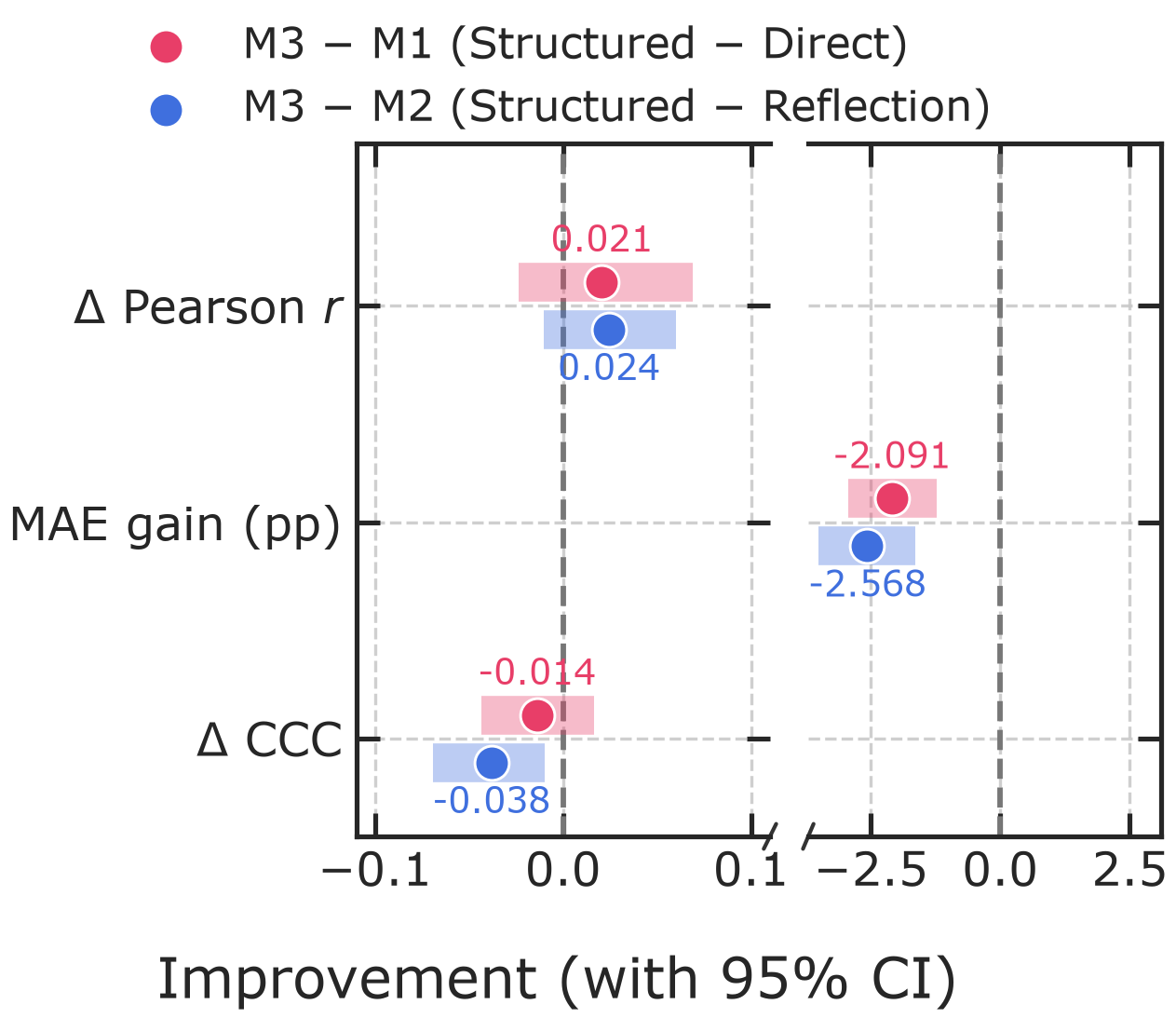}
    \caption{\textbf{\texttt{qwen3.8-27b}: intermediate-process elicitation effects.}
    Changes in intention fidelity under structured elicitation (M3) relative to direct elicitation (M1) and unstructured reflection (M2). Bars show creative-bootstrap 95\% CIs.}
    \label{fig:qwen_E2_method}
\end{figure}

\begin{figure}[t]
    \centering
    \includegraphics[width=0.8\linewidth]{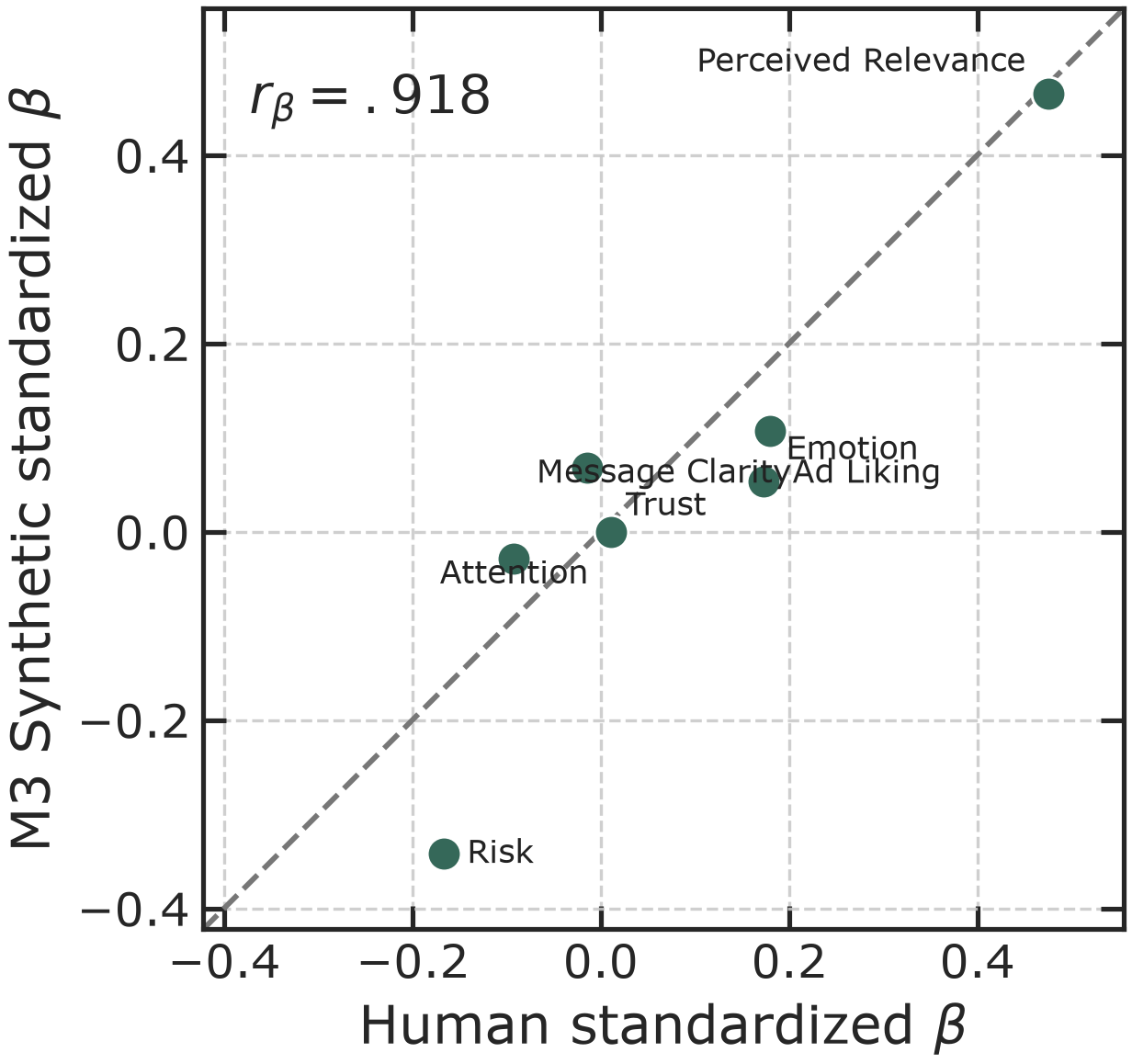}
    \caption{\textbf{\texttt{qwen3.8-27b}: intermediate--outcome correspondence.}
    Human versus synthetic standardized coefficients relating the seven intermediate constructs to overall intention under M3. The dashed line denotes equality.}
    \label{fig:qwen_E2_structural}
\end{figure}

The \texttt{qwen3.8-27b} replication supports the process-level findings but not the small improvement in absolute response fidelity observed with Gemini. Relative to M1, structured elicitation produces little change in Pearson correspondence ($\Delta r=.021$, 95\% CI $[-.024,.069]$) and increases MAE by 2.09 points on the 0--100 scale ($[1.23,2.94]$), with no improvement in CCC. The intermediate response structure nevertheless shows strong correspondence with humans: standardized intermediate--outcome coefficients correlate at $r_{\beta}=.918$, with perceived relevance the strongest positive association in both human ($\beta=.476$) and synthetic ($.465$) responses. As with Gemini, the same constructs explain more within-creative variation in synthetic intentions ($R^2=.825$) than in human intentions ($.655$; $\Delta R^2=.170$, 95\% CI $[.124,.213]$). The process-level correspondence and stronger synthetic intermediate--outcome coupling therefore replicate across models, while the effect of structured elicitation on absolute response fidelity varies by model.

\subsection{RQ3: Population Fidelity and Calibration}
\label{app:E3}

\subsubsection{Full Held-Out Calibration Results}

The primary calibration analysis uses matched human responses to estimate the C1--C3 transformations and evaluates all conditions on the same respondent-disjoint holdout. Table~\ref{tab:e3_heldout} reports population and individual-fidelity metrics across C0--C3.

\begin{table*}[t]
\centering
\fontsize{8}{8}\selectfont
\caption{Population fidelity across calibration stages on held-out respondents.
The SD ratio targets $1$; lower values are better for the remaining error metrics, and higher Pearson $r$ indicates greater individual correspondence. Shaded cells highlight the primary metric corresponding to the new calibration target introduced at each stage.}
\label{tab:e3_heldout}
\small
\setlength{\tabcolsep}{4pt}
\begin{tabular}{lcccccc}
\toprule
Condition
& SD ratio
& $W_1$
& Corr.\ MAE
& Coef.\ MAE
& Pearson $r$
& Ind.\ MAE \\
\midrule
C0 (\textit{Raw})
& 0.579 & 0.110 & 0.163 & 0.217 & 0.452 & 0.183 \\
C1 (\textit{Marginal})
& \cellcolor{improve}1.067 & 0.119 & 0.133 & 0.144 & 0.436 & 0.234 \\
C2 (\textit{Joint})
& 1.034 & \cellcolor{improve}0.077 & \cellcolor{improve}0.068 & 0.137 & 0.428 & 0.211 \\
C3 (\textit{Structural})
& 1.002 & 0.068 & 0.068 & \cellcolor{improve}0.119 & 0.426 & 0.206 \\
\bottomrule
\end{tabular}
\end{table*}

\subsubsection{Generalization to Unseen Creatives}

\begin{figure}[t]
    \centering
    \includegraphics[width=\linewidth]{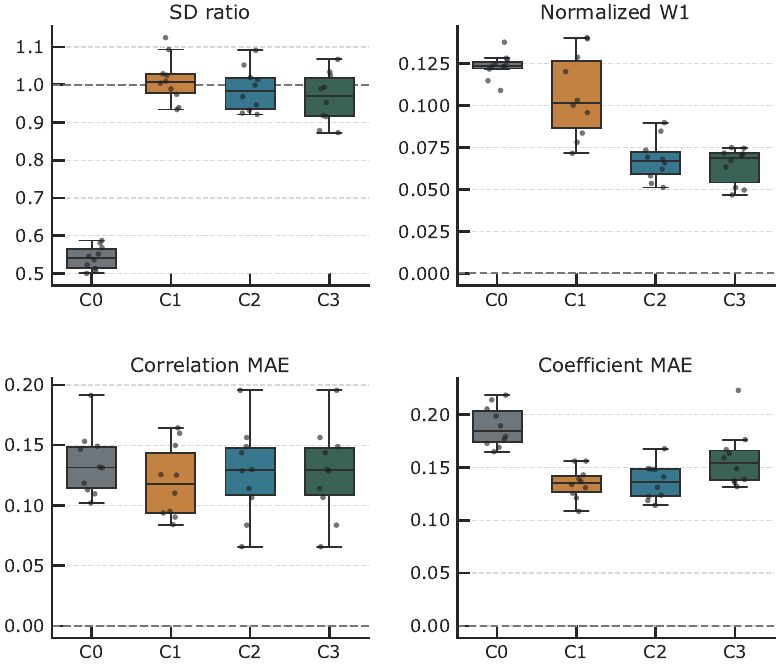}
    \caption{\textbf{Calibration across unseen creatives.}
    Distributions of SD ratio, normalized Wasserstein-1 ($W_1$), pairwise correlation MAE, and intermediate--outcome coefficient MAE across 10 creative-disjoint splits. Points denote individual splits. The SD ratio targets $1$; the remaining metrics target $0$.}
    \label{fig:e3_creative}
\end{figure}

We assess calibration transport using repeated creative-disjoint splits with no creative overlap between calibration and evaluation sets. Figure~\ref{fig:e3_creative} reports the resulting distributions across splits. Dispersion correction transfers relatively well, whereas higher-order corrections show less consistent improvement under creative shift.

\subsubsection{Cross-Model Replication}

\begin{figure}[t]
    \centering
    \includegraphics[width=\linewidth]{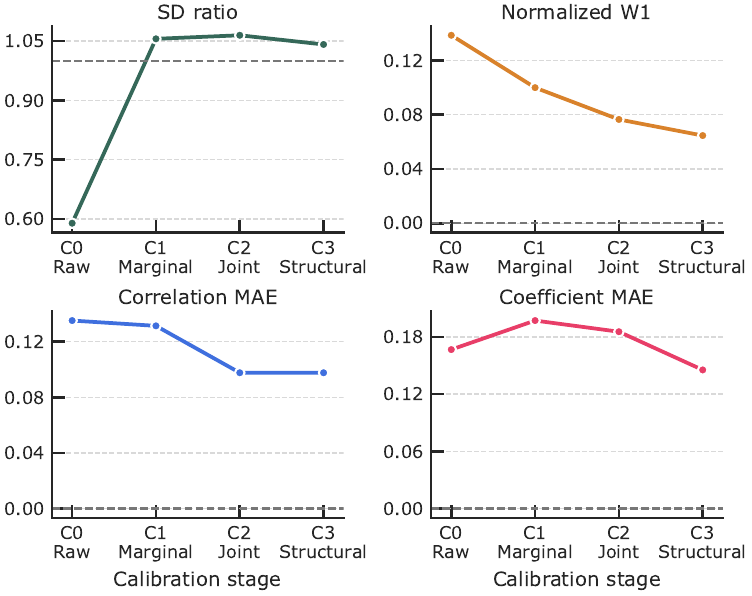}
    \caption{\textbf{\texttt{qwen3.8-27b}: population fidelity across calibration stages.}
    Population-fidelity metrics across C0--C3 on held-out respondents. The SD ratio targets $1$; the remaining metrics target $0$.}
    \label{fig:qwen_E3_calibration}
\end{figure}

The \texttt{qwen3.8-27b} replication shows a similar pattern of targeted population calibration. On held-out respondents, C1 moves the synthetic-to-human SD ratio from $.590$ to $1.055$ and reduces normalized $W_1$ from $.139$ to $.100$. C2 further reduces correlation MAE from $.131$ to $.098$, while C3 reduces intermediate--outcome coefficient MAE from $.185$ to $.145$. Individual-level Pearson correspondence remains largely unchanged across the calibration sequence ($r=.399$ at C0 and $.390$ at C3). Figure~\ref{fig:qwen_E3_calibration} reports the corresponding calibration results.

\subsection{Forced-Choice Preference Study}
\label{app:E4}

\begin{table*}[t]
\centering
\caption{Forced-choice explanation themes for human and Gemini responses. Percentages are multi-label prevalence across 1,925 explanations per source.}
\label{tab:e4-reasons}
\small
\begin{tabular}{p{0.62\textwidth}rr}
\toprule
\textbf{Category} & \textbf{Human (\%)} & \textbf{Gemini L3 (\%)} \\
\midrule
Authentic human presence and relatable format & 14.2 & 8.7 \\
Clarity, conciseness, and informativeness & 50.6 & 85.4 \\
Visual aesthetic appeal and design & 30.7 & 27.9 \\
Production quality: audio, music, and editing & 10.4 & 3.3 \\
Engagement, pacing, novelty, and narrative & 27.4 & 28.1 \\
Trust, credibility, and promotional incentives & 7.6 & 6.3 \\
Personal relevance and use-case fit & 10.9 & 43.7 \\
\bottomrule
\end{tabular}
\end{table*}

\begin{table}[t]
\centering
\caption{Agreement between rating-based creative orderings and human forced-choice majorities. Values report the number and percentage of pairs with matching winners.}
\label{tab:e4-identified-agreement}
\small
\begin{tabular}{lcc}
\toprule
\textbf{Rating source} &
\makecell{\textbf{Clear majority}\\\textbf{($n=12$)}} &
\makecell{\textbf{BH-adjusted}\\\textbf{($n=5$)}} \\
\midrule
Human     & 7/12 (58.3\%) & 2/5 (40.0\%) \\
Gemini L1 & 5/12 (41.7\%) & 3/5 (60.0\%) \\
Gemini L2 & 7/12 (58.3\%) & 4/5 (80.0\%) \\
Gemini L3 & 7/12 (58.3\%) & 4/5 (80.0\%) \\
Gemini L4 & 6/12 (50.0\%) & 4/5 (80.0\%) \\
Qwen L1   & 3/12 (25.0\%) & 2/5 (40.0\%) \\
Qwen L2   & 4/12 (33.3\%) & 2/5 (40.0\%) \\
Qwen L3   & 6/12 (50.0\%) & 3/5 (60.0\%) \\
Qwen L4   & 5/12 (41.7\%) & 2/5 (40.0\%) \\
\bottomrule
\end{tabular}
\end{table}

\subsubsection{Study Design and Pair Construction}

The forced-choice study contains 1,925 judgments from 706 respondents across 38 same-product creative pairs. Some pairs compare creatives from different campaign contexts to capture differences in execution or value proposition.
For each pair, we predict the preferred creative as the one with higher mean click intention in the single-creative evaluation. Of the 38 pairs, two lack comparable ratings and two have tied human preferences, leaving 34 pairs for analysis.

\subsubsection{Preference Identification and Uncertainty}

For each pair, the human-majority winner is the creative selected by more than 50\% of respondents. We estimate 95\% bootstrap intervals for the human choice share by resampling respondent votes. Among the 34 pairs with comparable ratings and a defined majority, 12 have intervals excluding 50\% and form the clear-majority subset used in the main analysis. As a stricter robustness check, exact binomial tests with Benjamini--Hochberg correction identify five pairs at $q<.05$.

\subsubsection{Aggregate Agreement on Identified-Preference Pairs}

Table~\ref{tab:e4-identified-agreement} reports agreement between rating-based creative orderings and the human forced-choice majority for the 12 clear-majority pairs, with the five BH-adjusted pairs shown as a stricter subset. Rating-based winners are determined by mean click intention from the single-creative evaluation, with each pair weighted equally.

On the 12 clear-majority pairs, Gemini agreement is unchanged from L2 to L3 (58.3\%), despite the substantial L2-to-L3 gain in single-creative individual fidelity. Qwen increases from 33.3\% to 50.0\%, but the pattern does not establish a consistent transfer of behavioral-grounding gains to pairwise preference ordering. The five-pair BH-adjusted subset is reported as a descriptive robustness check.

\subsubsection{Open-Ended Explanation Analysis}

We conduct an exploratory LLM-assisted multi-label analysis of open-ended explanations, following prior work on LLM-supported qualitative coding \citep{than2025updating}. The analysis includes 1,925 human forced-choice explanations, 950 human single-creative explanations, and 1,925 Gemini L3 forced-choice explanations.

Separate seven-category codebooks were developed from sampled human explanations for each task and frozen before classification. Using \texttt{claude-sonnet-5}, each explanation was assigned zero or more categories based only on its text and the corresponding category definitions, without revealing whether the response was human or synthetic. We treat the resulting frequencies as exploratory descriptive measures.

Under the shared forced-choice taxonomy (Table~\ref{tab:e4-reasons}), human explanations most often emphasize clarity, visual design, and engagement. Gemini shows similar prevalence for visual design and engagement, while more frequently invoking clarity and personal relevance. Across tasks, human single-creative explanations more often emphasize curiosity, personal relevance, and value, whereas forced-choice explanations emphasize clarity, visual design, and engagement. Because the tasks use different codebooks, this cross-task contrast is descriptive rather than a matched category comparison. The pattern is consistent with prior work showing that joint and separate evaluation can make different attributes salient \citep{hsee1996evaluability}.

\end{document}